\documentclass[11pt,a4paper]{article}
\usepackage[fontset=fandol,heading=false,scheme=plain]{ctex}
\usepackage[margin=2.4cm]{geometry}
\usepackage{amsmath,amssymb}
\usepackage{booktabs,graphicx,array,multirow,adjustbox}
\usepackage{pgfplots,pgfplotstable}
\pgfplotsset{compat=1.18}
\usetikzlibrary{positioning,calc}
\usepackage[numbers,sort&compress]{natbib}
\usepackage{xcolor}
\usepackage[colorlinks=true,linkcolor=blue!60!black,citecolor=blue!60!black,urlcolor=blue!60!black]{hyperref}
\usepackage{caption}
\xeCJKsetup{CJKmath=true}
\newcommand{\paperTitle}{Latent Tools and Latent Context: Grounding Generation in Deterministic Sources}
\newcommand{\paperTitleZh}{隐工具与隐上下文——让生成依赖确定性资料}
\newcommand{\paperAuthor}{Liwei Zhang$^{1}$ \qquad ZhiMing Tong$^{1}$ \qquad Mochen Guan$^{1}$\\[0.2em]
Linzhe Li$^{1,*}$ \qquad Xinguang Xiao$^{2}$\\[0.3em]
\normalsize $^{1}$Landi Lab \qquad $^{2}$Antiy Labs \qquad $^{*}$Corresponding author\\
\normalsize\texttt{z@metiy.xyz} \quad \texttt{mynameistong@163.com} \quad \texttt{gmc@antiy.cn}\\
\normalsize\texttt{lilinzhe@antiy.cn} \quad \texttt{seak@antiy.cn}}
\newcommand{\paperAuthorZh}{张栗伟(Liwei Zhang)$^{1}$ \quad 童志明(ZhiMing Tong)$^{1}$ \quad 关墨辰(Mochen Guan)$^{1}$\\[0.2em]
李林哲(Linzhe Li)$^{1,*}$ \quad 肖新光(Xinguang Xiao)$^{2}$\\[0.4em]
\normalsize $^{1}$澜砥实验室(Landi Lab) \qquad $^{2}$安天实验室(Antiy Labs) \qquad $^{*}$通讯作者\\
\normalsize\texttt{z@metiy.xyz} \quad \texttt{mynameistong@163.com} \quad \texttt{gmc@antiy.cn}\\
\normalsize\texttt{lilinzhe@antiy.cn} \quad \texttt{seak@antiy.cn}}

\title{\paperTitle}
\author{\paperAuthor}
\date{December 2026}

\begin{document}

\IfFileExists{en.tex}{%
\maketitle
\begin{abstract}
A generator's knowledge lives in its parameters. Knowledge that appeared after training (new knowledge) or that exists only inside an organization (hidden knowledge) is out of its reach, yet it often fabricates answers about such knowledge with full confidence. Existing approaches either train this knowledge into the model, which is slow and must be repeated whenever the knowledge changes, or put the sources into the context as text, so that the context grows with the sources. We propose zmem, which lets the inference server supply deterministic sources during generation at the model's request: the model writes a search instruction on a line of its own in its thinking (a latent tool); the server executes it in place and writes the matching material as a ``page'', which the generator itself encodes into K/V and which is mounted on all full-attention layers (latent context). The page is visible to every token generated afterwards, but it never enters the sequence or the conversation text, and generation is not interrupted. The server's document store uses an inverted literal index: a search over 312 MB of sources takes 1.2 ms on average, and adding or deleting documents takes effect at once; pages are cached by content and reused across requests. We implemented and evaluated zmem on LD3, a byte-level hybrid-attention model, and on Qwen3.5-9B, and reach four conclusions. First, for knowledge the model does not have, generation can rely on deterministic sources instead of having the knowledge trained in: on a private tool table and an engineering handbook the model answers 3/16 and 0/12 correctly without sources, and every wrong answer is fabricated; with source pages mounted it answers 15/16 and 9/12, on par with putting the source text in context, with prompts 10–14 times shorter; when the model issues search instructions itself in its thinking, it answers 44/48 held-out questions on synthetic memos and 11/13 on the private handbook and tool table. Second, when the page is encoded by the generator itself and mounted on all full-attention layers, part of its content can be read out without training, and all of it once a small LoRA is added; our comparisons are not sufficient to isolate the role of the encoder. Third, with pages pre-mounted and thinking off, text pages can be read without training; pages mounted midway through thinking, and the digits on pages, are trusted and copied verbatim only after training, and the habit of using the sources when they are available is formed by on-policy preference training; on arithmetic, a controlled test, the trained model reads the page correctly 193/194 times and scores on par with using no tools; on Qwen3.5-9B the same training framework raises held-out question answering on synthetic memos from 0/48 to 42/48. Fourth, pages do not occupy the context: over 8 turns of source-based question answering, prefill per turn drops from 2.7–2.9 s to 0.49 s; on first access, encoding a page costs about as much as prefilling the source text, so the gain comes from reuse; on the server implementation, a page cache hit cuts time to first token from 2.0 s to 0.23 s. In addition, on DeepSeek-V4-Flash, whose attention combines a sliding window with compressed KV, the model uses pages without any training: with pre-mounted pages it matches source text in context while writing 13–19 times fewer tokens into the dialogue sequence; when pages are actually written into the KV and mounted mid-thinking, calculator pages are unaffected, while held-out question answering with search pages drops from 53/61 under prefix replay to 37/61, reaching 47/61 after improving how pages are encoded, and the remaining gap is tied to the thinking already written not seeing the page; with many pages the pages must be encoded together, as 32 mounted pages score 9/30 when encoded separately and 30/30 when encoded together.

\end{abstract}
\noindent\small This document contains the full paper in English followed by the full paper in Chinese (p.~\pageref{sec:zh}). Both versions describe the same design and report the same numbers.
\normalsize
\section{Introduction}
What a generator knows is stored in its parameters. This knowledge is probabilistic: the model answers accurately about facts it has seen often and vaguely about facts it has seen rarely. Two kinds of knowledge are out of its reach. One is \textbf{new knowledge}, which appears after training, such as an interface changed only last week; the other is \textbf{hidden knowledge}, which is never made public and exists only inside an organization, such as a team's internal command-line tool or a private handbook. Asked about either kind, the model often still gives a fluent but wrong answer.

To let a model use knowledge it lacks, existing approaches take one of two routes. The first trains the knowledge into the parameters through continued pretraining or fine-tuning. This is slow, must be redone whenever the knowledge changes, and injecting new knowledge through fine-tuning makes the model more prone to fabrication \citep{gekhman2024finetuning}. The second puts the knowledge into the context: retrieval augmentation \citep{lewis2020rag} splices source passages into the prompt as text, and tool calling \citep{schick2023toolformer} writes the tool output back into the conversation as a message. This route needs no retraining, but the sources occupy sequence positions: the more sources and the longer the conversation, the slower the prefill and the larger the KV cache; tool calling usually also has to stop generation, execute the call on the client, and send a new request that carries the result.

Our starting point is that the inference server is a good place to supply sources. The server controls generation, so it can run a query or a computation in place at the moment the model needs it, without stopping generation; the server also controls the inputs to attention, so the sources need not enter the sequence as text but can be handed to the attention layers directly as K/V. The first two generators in this paper use a \textbf{hybrid-attention} architecture: some layers are \textbf{full-attention layers} that attend over the whole history, and the rest are gated linear recurrent layers such as Gated DeltaNet \citep{yang2025gdn}. Section 6.9 also tests zmem without training on DeepSeek-V4-Flash, whose attention combines a sliding window with compressed KV. We call the mechanism \textbf{zmem}; it has two parts:

\begin{itemize}
\item \textbf{Latent tool}: the generator writes an instruction on a line of its own in its thinking, for example \texttt{\#!检索: tb push} (we keep the instruction strings in Chinese exactly as the model writes them; \texttt{\#!检索:} means ``search'', and this line looks up how to use an internal command-line tool). The moment the line is finished (a newline is written), the server executes it; the model receives no returned tokens.
\item \textbf{Latent context}: the server writes the result as a fixed-length piece of text, called a \textbf{page}; the generator itself runs a short forward pass over it, and the K/V of each full-attention layer is taken and mounted in front of the sequence K/V. Every token generated afterwards can see the page, but the page is not in the sequence and does not appear in the conversation text. The model copies the line it needs from the page into its thinking and continues reasoning.
\end{itemize}
By \textbf{deterministic sources} we mean sources whose content is fixed and can be checked: original documents, database records, results computed by programs, as opposed to the probabilistic memory in the parameters. Of the gains zmem brings, the most important is the first: for knowledge the model does not have, \textbf{generation can rely on deterministic sources}. The model need not remember the answer; it only needs to know what to look up and how to use what it finds, and whether the answer is right depends mainly on the sources themselves and on whether block selection hits. Such knowledge therefore no longer has to be trained into the model, and once the document store is updated, the next search uses the new sources. The other gains all follow from ``sources go through attention, not through the context'': the context does not grow with the sources; pages are position-independent and can be reused across requests; a query completes within one generation, with no client round trip; and the generator's parameters stay unchanged, with only a small low-rank adapter (LoRA \citep{hu2021lora}) added. zmem belongs to the same family as our quality checker \citep{zhang2026qc}: the inference server reads the model's output during generation and acts on it; the quality checker checks and corrects the output, while zmem supplies sources at the model's request.

Mounting sources onto attention does not work by itself. This paper answers three questions: how a page must be encoded and where it must be mounted for the model to read it; how the server should recognize instructions, run queries and manage pages so that generation is not interrupted and stays fast; and how the model learns to read pages and to actually use the sources when they are available. Correspondingly, the design of zmem has four key points:

\begin{enumerate}
\item \textbf{The page is encoded by the generator itself and mounted on all full-attention layers} (Section 3.3).
\item \textbf{Triggered by line, executed in place} (Sections 3.2 and 3.6). An instruction triggers only when it stands on a line of its own and ends with a newline, and lines inside tool-call segments and code blocks never trigger; the server executes it within the generation loop, and under speculative decoding \citep{leviathan2023speculative} it truncates at the instruction line before mounting the page.
\item \textbf{A fast document service} (Sections 3.4 and 3.5). The document store uses an inverted literal index, and adding or deleting documents takes effect at once; pages are encoded at canonical positions, cached by content, and rotated to the target position when mounted, following position-independent caching \citep{hu2024epic,li2026inferscale}.
\item \textbf{Two training stages let the model use the sources} (Section 4). Page-reading SFT (supervised fine-tuning) teaches the ability to read pages; on-policy preference training (the training data are sampled by the model being trained) forms the habit of using the sources.
\end{enumerate}
The experiments support five main conclusions:

\begin{enumerate}
\item \textbf{For knowledge the model does not have, generation can rely on deterministic sources, without training the knowledge in} (Section 6.2). On a private tool table and an engineering handbook, the model answers 3/16 and 0/12 correctly without sources, and every wrong answer is fabricated; with source pages pre-mounted per question it answers 15/16 and 9/12, on par with putting the source text in context, with prompts 10–14 times shorter. When the model issues search instructions itself in its thinking, it answers 44/48 held-out questions on synthetic memos and 11/13 on the private handbook and tool table.
\item \textbf{When the page is encoded by the generator itself and mounted on all full-attention layers, part of it can be read out without training} (Section 6.4). With all 16 layers mounted, readout is 12/40 without training and 40/40 with a small LoRA; an external encoder on two layers and the generator's own encoding on two layers both give 0/40. Because the external encoder was tested only on two layers, these comparisons are not sufficient to isolate the role of the encoder.
\item \textbf{With pages pre-mounted and thinking off, text pages can be read without training; pages mounted midway through thinking, and the digits on pages, are trusted and copied verbatim only after training, and the habit of using the sources comes from on-policy preference training} (Sections 6.2, 6.3, 6.5 and 6.6). Without training, the model answers 14/16 on the private tool table; with a page-reading LoRA trained only on memo pages, it still does not read the digits on calculator pages during thinking; on arithmetic, a controlled test, after both training stages it reads the page correctly 193/194 times and scores on par with using no tools (78/80). On Qwen3.5-9B the same training framework raises held-out question answering on synthetic memos from 0/48 to 42/48.
\item \textbf{Pages do not occupy the context, and the document service is fast enough} (Section 6.7). On the MLX implementation, over 8 turns of source-based question answering, prefill per turn drops from 2.7–2.9 s to 0.49 s; on first access, encoding a page costs about as much as prefilling the source text, and prefill plus cold encoding over the 8 turns totals 20.2 s, against 22.3 s with the source text in context. On the server implementation, a page cache hit cuts time to first token from 2.0 s to 0.23 s. The server's document store searches 312 MB of sources in 1.2 ms on average.
\item \textbf{A stronger model uses pages without training; with real mounting, search pages mounted mid-thinking still fall short} (Section 6.9). DeepSeek-V4-Flash with no LoRA matches source text in context with pre-mounted pages, and its dialogue sequence stays at 67 tokens with 32 pages mounted; once pages are actually written into the KV, calculator pages mounted mid-thinking are read correctly 91/92 times, and held-out question answering with search pages scores 37/61 (53/61 under prefix replay), or 47/61 after improving how pages are encoded; with many pages they must be encoded together (9/30 against 30/30 with 32 pages).
\end{enumerate}
The rest of the paper is organized as follows. Section 2 reviews related work. Section 3 presents the design of zmem: overview, instruction protocol, page encoding and mounting, page cache, document service, and in-place execution with the protocol guard. Section 4 describes how the generator is trained to read and use pages. Section 5 introduces the four implementations. Section 6 is the evaluation: it first examines whether generation can rely on the sources, then uses arithmetic as a controlled test of page reading, then looks at the mounting method, the role of each training stage and a reproduction on another model, then at overhead and retrieval methods, and finally at whether a larger model can use zmem without training. Sections 7 and 8 give limitations and conclusions. A running example threads through the paper: a user asks how to push a batch of data points at once with the team's internal command-line tool \texttt{tb}, hidden knowledge the model cannot have learned from public corpora; the model writes \texttt{\#!检索: tb push} in its thinking, the server hits the \texttt{tb push} block of the tool table and mounts it as a page, and the model copies the \texttt{--points} line from the page into its thinking and answers from it. Section 6.2 reports the measured result for this question.

\section{Background and Related Work}
zmem touches four lines of work: tool calling and retrieval during generation, handing external knowledge to attention as K/V, reuse of precomputed KV, and the cost of training new knowledge into the parameters. This section explains how zmem relates to each; every individual component has precedents, and the end of the section explains that what sets zmem apart is the combination and the placement.

\textbf{Tool calling and retrieval during generation.} Toolformer lets the model itself insert API calls such as a calculator and search into its text \citep{schick2023toolformer}; TALM \citep{parisi2022talm} and ToolkenGPT \citep{hao2023toolkengpt} also let the model call tools during generation, the latter representing tools as learnable special tokens; ReAct interleaves reasoning and acting \citep{yao2022react}, and PAL hands computation to an interpreter \citep{gao2022pal}. On reasoning models, Search-o1 lets the model issue search queries on its own midway through its thinking \citep{li2025searcho1}, Search-R1 trains multi-turn retrieval with reinforcement learning \citep{jin2025searchr1}, and ReaLM-Retrieve learns when to retrieve \citep{guo2026when}. On the retrieval-augmentation side, RAG \citep{lewis2020rag} and REPLUG \citep{shi2023replug} condition generation on retrieved passages, Self-RAG lets the model decide when to retrieve \citep{asai2023selfrag}, and FLARE retrieves actively and rewrites when confidence is low \citep{jiang2023flare}. In all these works the results return to the sequence as tokens: they are either written into the context or inserted back into the reasoning chain. On the systems side, InferCept lets the inference server keep the KV during tool calls to avoid recomputing the whole segment \citep{abhyankar2024infercept}, and Conveyor executes tool calls early during decoding \citep{xu2024conveyor}, but tool results are still appended as new tokens. zmem inherits the practice of ``the model writes an instruction line during generation''; the difference is that the instruction is executed in place inside the server and the result does not enter the sequence.

\textbf{Handing external knowledge to attention as K/V.} The closest work to zmem is Memory³ \citep{yang2024memory3}: it encodes a knowledge base offline into sparse K/V of the same model, and during decoding performs a vector search every 64 generated tokens, swapping in new memories and continuing generation; the memories do not enter the token sequence. zmem differs from it in that search is triggered by the model explicitly writing an instruction in its thinking, not automatically at fixed intervals; besides search there are deterministic tools such as the calculator; what is mounted is the complete K/V of all full-attention layers; and no pretraining from scratch is needed, only a small LoRA trained on an existing model. KBLaM encodes knowledge triples into K/V with an external sentence encoder and mounts them all at the start of the request \citep{wang2024kblam}; Knowledge Packs precomputes the KV of knowledge text with the same model and injects it, without training \citep{pustovit2026knowledgepacks}; Knowledge Capsules \citep{ju2026capsules} and InferScale \citep{li2026inferscale} also inject precomputed K/V before generation. In all these methods, what to inject is decided externally before the request begins, while zmem mounts in the middle of generation at the model's request. Another class of methods connects external information through a separate encoder or an extra attention channel: RETRO uses cross-attention and retrieves once every 64 tokens \citep{borgeaud2021retro}, CEPE encodes long inputs in parallel with a small encoder \citep{yen2024cepe}, xRAG compresses a document into a single embedding token \citep{cheng2024xrag}, and TokenMem opens a separate knowledge channel for a frozen model \citep{yu2026tokenmem}; these methods train the external encoder or the new channel specifically. zmem adds no new channel: the page is encoded by the generator itself and goes through the existing self-attention; in our setting, the K/V produced by a small external encoder trained for only a few steps cannot be read (Section 6.4). Memorizing Transformers \citep{wu2022memorizing}, LongMem \citep{wang2023longmem}, Focused Transformer \citep{tworkowski2023focused} and Unlimiformer \citep{bertsch2023unlimiformer} retrieve context the model itself has read, with the aim of extending the context rather than bringing in external deterministic sources.

\textbf{Reuse of precomputed KV and position-independent caching.} Prompt Cache \citep{gim2023promptcache}, RAGCache \citep{jin2024ragcache} and CAG \citep{chan2024cag} reuse precomputed context KV; Block-Attention \citep{ma2024blockattention}, TurboRAG \citep{lu2024turborag} and KVLink \citep{yang2025kvlink} encode retrieved blocks independently, reassign positions, and fine-tune the model to adapt; APE \citep{yang2025ape}, CacheBlend \citep{yao2024cacheblend} and CacheFocus \citep{lee2025cachefocus} use no training or only a small amount of recomputation. EPIC \citep{hu2024epic}, MEPIC \citep{wang2025mepic}, LazyAttention \citep{xia2026lazyattention} and InferScale \citep{li2026inferscale} store keys without rotary position embedding (RoPE \citep{su2021roformer}) applied and apply positions at mount time, so that the same KV can be reused at any position; precompiled KV can also be spliced into any context after rotary repositioning \citep{li2026notes}. zmem's page cache (Section 3.4) adopts the same approach, and we do not claim it as a contribution. In these works the blocks are still part of the prompt and are placed at the start of the request; zmem's pages are outside the sequence and are mounted in the middle of generation.

\textbf{The cost of training new knowledge into the parameters.} When new knowledge is injected by fine-tuning, the model learns it slowly and, once it has learned it, hallucinates more \citep{gekhman2024finetuning}; on long-tail knowledge, parametric memory is unreliable and retrieval helps most \citep{mallen2022trust}. Whether document knowledge is distilled into pluggable LoRAs \citep{caccia2025knowledge,su2025parametric}, a KV is trained for each corpus \citep{eyuboglu2025cartridges}, parametric memory is enlarged \citep{berges2024memory}, or new knowledge is injected into memory experts \citep{xu2026ring}, the knowledge still has to be trained in, and a change in the sources means retraining. zmem's LoRA only learns ``use the sources when they are available'' and is independent of their content. Putting the sources into the context also does not guarantee they are used: models make poor use of information in the middle of a long context \citep{liu2023lost}.

\textbf{What sets zmem apart.} Each of the components above has precedents: the model triggering tools during generation, K/V encoded by the same model that does not enter the sequence, position-independent KV caching, and the inference server handling calls in the middle of generation. What sets zmem apart is the combination and the placement: it is triggered by the model explicitly writing an instruction line in its thinking; the calculator and search go through the same mechanism and are executed in place inside the inference server, without interrupting generation; the result is encoded by the generator itself, mounted on all full-attention layers, and kept out of the sequence; and on an existing hybrid-attention model only a small LoRA is trained, with page-reading SFT and on-policy preference training making the model actually use the sources. Among the works we found (as of November 2026), none combines these points.

\section{Design}
This section answers the first two questions: in what form, encoded by whom and mounted where the sources must be for the model to read them during generation; and how the server should recognize instructions, run queries and manage pages so that generation is not interrupted and stays fast. Section 3.1 gives an overview, and Sections 3.2–3.6 cover in turn the instruction protocol, page encoding and mounting, the page cache, the document service, and in-place execution with the protocol guard. This section describes only what the server implements; differences between the evaluation scripts and the server are given in Sections 5 and 6.1.

\subsection{Overview}
\begin{figure}[htbp]
\centering
\begin{tikzpicture}[font=\small, >=stealth,
  box/.style={draw, rounded corners=2pt, minimum height=0.95cm, align=center, inner sep=4pt},
  tok/.style={draw, minimum height=0.65cm, align=center, inner sep=2pt, font=\footnotesize},
  kv/.style={draw, minimum height=0.75cm, align=center, inner sep=2pt, font=\footnotesize},
  lab/.style={font=\footnotesize, align=center}]
\node[kv, minimum width=3.6cm, fill=black!12, dashed] (pkv) at (1.4,2.5) {page K/V\\(not in the sequence)};
\node[kv, minimum width=8.2cm, right=0pt of pkv] (skv) {sequence K/V\\(causal mask)};
\node[lab, above=2pt of pkv.north east] {every full-attention layer (16 in LD3)};
\node[tok, minimum width=2.0cm] (t1) at (1.0,0) {... thinking};
\node[tok, minimum width=3.2cm, right=0pt of t1, fill=black!12] (t2) {{\ttfamily\#!检索: tb push}};
\node[tok, minimum width=4.1cm, right=0pt of t2, fill=black!5] (t3) {{\ttfamily 资料页:-{}-points FILE|-}};
\node[tok, minimum width=2.4cm, right=0pt of t3, dashed] (t4) {continues ...};
\node[lab, below=2pt of t1.south west, anchor=north west] {generator output};
\node[box, minimum width=3.1cm] (srv) at (5.3,-2.3) {server runs it\\\footnotesize search / calculator};
\node[box, minimum width=3.1cm] (enc) at (-0.4,-2.3) {encode page\\\footnotesize by the generator};
\node[box, minimum width=3.1cm] (cache) at (11.2,-2.3) {page cache\\\footnotesize keyed by content};
\draw[->] (t2.south) -- node[right, lab] {fires at newline} (srv.north);
\draw[->] (srv.west) -- node[above, lab] {page} (enc.east);
\draw[<->, dashed] (srv.east) -- node[above, lab] {hit: reuse} (cache.west);
\draw[->] (enc.west) -- ++(-0.6,0) |- node[pos=0.25, left, lab] {mount} (pkv.west);
\draw[->, dashed] (pkv.south east) to[bend left=12] node[pos=0.55, right, lab] {visible from the next token} (t3.north);
\end{tikzpicture}
\caption{One latent-tool call in zmem (illustration). The model writes a search instruction in its thinking (\texttt{\#!检索:}, ``search''; protocol strings are kept in Chinese as the model writes them); at the newline the server searches the document store and writes the matching chunk as a page. The generator encodes the page itself, and its K/V are mounted before the sequence K/V in every full-attention layer. On the next line the model copies the relevant line of the page after the prefix \texttt{资料页:} (``source page:'') and answers; the page never enters the sequence, and the transcript contains no search result.}
\label{fig:arch-en}
\end{figure}
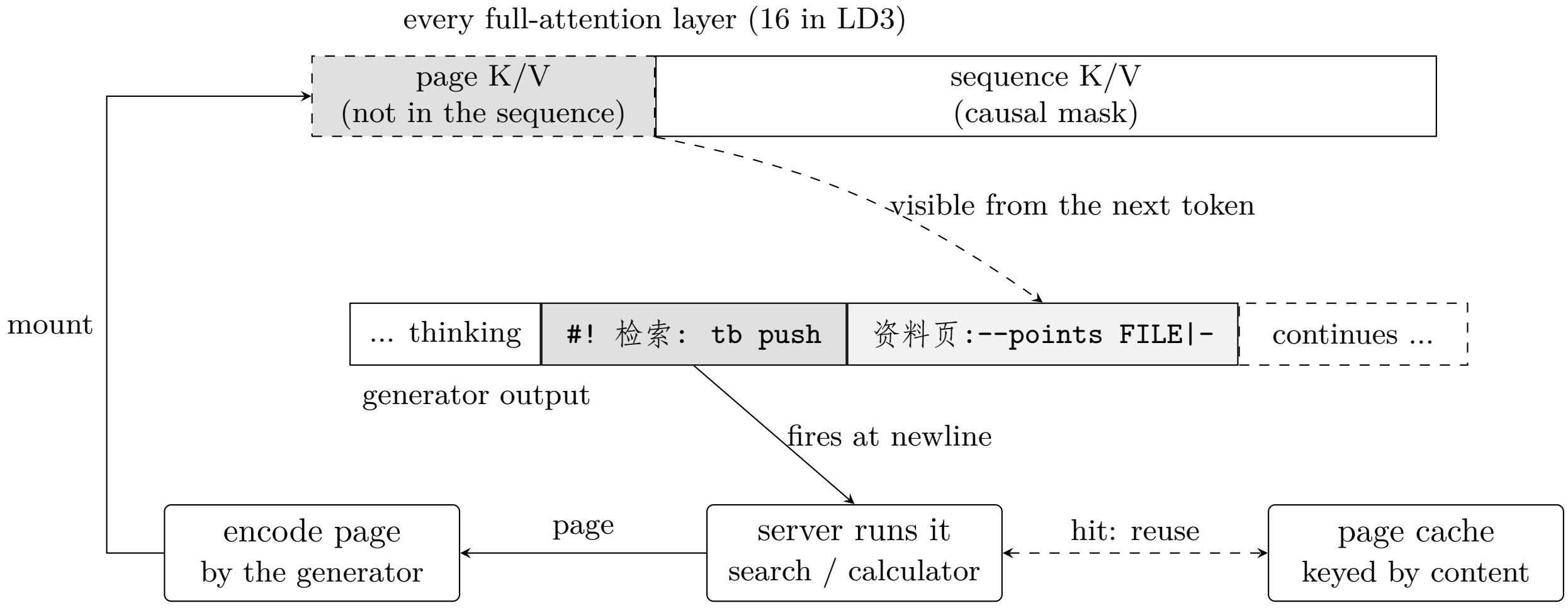

Figure 1 shows one latent tool call. The model reasons inside \texttt{\textless{}think\textgreater{}} as usual; when it needs external information, it writes \texttt{\#!tool: argument} on a line of its own. When this line ends with a newline, the server parses and executes the instruction and writes the result as a page; the page is encoded by the generator itself, and its K/V is mounted on all full-attention layers. The page is visible from the next token the model generates. The model copies what it needs from the page into its thinking (for search, one line of source text after the prefix \texttt{资料页:}, meaning ``source page:''; for the calculator, \texttt{= result}), then continues reasoning. The whole process completes within one generation; the conversation text contains only the instruction lines and copied lines the model wrote itself, never the tool results themselves.

Both generators in this paper use a hybrid-attention architecture: LD3 is converted from Qwen3.8-27B to byte level, one byte per token \citep{zhang2026onebyte}, with 64 layers, of which 48 are Gated DeltaNet layers and 16 are full-attention layers (one in every 4 layers); Qwen3.5-9B has 32 layers, of which 8 are full-attention layers. Pages are mounted only on full-attention layers, so the Gated DeltaNet layers cannot see them (discussed in Section 7).

\subsection{Latent tools: line-triggered instructions}
\textbf{Format.} An instruction is a line of its own: it starts with \texttt{\#!}, followed by a tool name without whitespace, a colon and the argument, and ends with a newline. The server implements two tools:

\begin{itemize}
\item \texttt{\#!检索: keyword} (search). The keyword is an entity or a date plus a category word, for example \texttt{tb push} or \texttt{3 月 5 日 值日} (who is on duty on that date), not a whole sentence; \texttt{\#!检索@文档名: keyword} (\texttt{文档名} is a document name) restricts the search to one document. This is the main use of zmem.
\item \texttt{\#!计算器: formula} (calculator). The formula contains only digits, decimal points, the four arithmetic operations and parentheses, with no equals sign, units or percent sign. The computation itself is not hard; we use it as a controlled test whose results can be checked exactly, to test whether the model can copy new digits verbatim from a page (Section 6.3).
\end{itemize}
The model writes instructions inside \texttt{\textless{}think\textgreater{}}, in both training and examples; the instruction line is part of the thinking, so whether the user sees it is decided the same way as whether the thinking is shown.

\textbf{Line-based recognition.} The server keeps a line buffer on the generation stream and decides whether a line is an instruction only once the line is complete (a newline is reached); a \texttt{\#!} that is not at the start of a line, or an unfinished line, does not trigger. To avoid false triggers, two kinds of lines are always skipped: lines in tool-call segments (between \texttt{\textless{}tool\_call\textgreater{}} and \texttt{\textless{}/tool\_call\textgreater{}}), and lines in code blocks (opened and closed by a line starting with three backticks or \texttt{\textasciitilde{}\textasciitilde{}\textasciitilde{}}). Script first lines common in code, such as \texttt{\#!/usr/bin/env python3}, and lines in code or tool arguments that happen to look like instructions are never executed. Both states are reset when a new message begins. The prompt itself goes through the same rules: when the prompt ends with a complete instruction line, the server executes it before prefill and the page is visible to the whole prompt, which amounts to pre-mounting a page; when the prompt ends with half an instruction line (such as \texttt{\#!检索: }), the instruction triggers after the model completes the keyword.

\textbf{Page content.} Pages come in four formats, by tool and outcome (Table 1). On a search miss the page reads \texttt{资料里没有找到「关键词」} (``not found in the sources: keyword''). On a calculator error the page gives a classified reason after \texttt{错误:} (``error:''; empty formula, equals sign, text or units, unbalanced parentheses, division by zero, etc.), so that the model can rewrite the formula.

\begin{table}[htbp]
\centering
\footnotesize
\caption{Page content format.}
\label{tab:pagefmt-en}
\begin{adjustbox}{max width=\textwidth}
\setlength{\tabcolsep}{3.5pt}
\begin{tabular}{lll}
\toprule
Tool & Hit / success & Miss / error \\
\midrule
Search & Source text of the top 3 blocks hit & One page \texttt{资料里没有找到「关键词」} \\
Calculator & \texttt{\#!计算器: expression}, newline, \texttt{= result} & \texttt{\#!计算器: expression}, newline, \texttt{错误: reason} \\
\bottomrule
\end{tabular}
\end{adjustbox}
\end{table}
What the model does after reading the page is also part of the protocol: after a search page, it first copies the relevant line of source text after \texttt{资料页:} and then answers from it; if the page does not contain the answer, it answers ``资料里没有'' (``not in the sources'') and does not make one up; after a calculator page, it writes \texttt{= result} and continues.

\subsection{Latent context: page encoding and mounting}
A page is a fixed-length piece of text: a search page is 1 KB and a calculator page is 256 bytes. The page body is wrapped in a role wrapper: LD3 uses \texttt{\textless{}\textbar{}im\_start\textbar{}\textgreater{}reference} at the start and \texttt{\textless{}\textbar{}im\_end\textbar{}\textgreater{}} at the end, and Qwen3.5-9B uses \texttt{zmemory} as the role name; the remainder up to the fixed length is padded with newlines.

\textbf{Encoding.} The page is encoded by a forward pass of \textbf{the generator itself}: no gradients, inference mode, and the page's K and V are taken at each full-attention layer.

\textbf{Mounting.} When each full-attention layer computes, the page's K/V is concatenated in front of the sequence K/V; the sequence part uses the causal mask as usual, and the page is visible to every position in the sequence. A per-layer learnable scalar bias (\textbf{page bias}, initialized to 0 and close to 0 after training, see Section 6.1) is added to the attention scores at page positions. Pages are mounted on \textbf{all} full-attention layers: with the page likewise encoded by the generator itself, part of the content can be read without training when all 16 layers are mounted, while nothing is read out when only two layers are mounted (Section 6.4). Our conjecture is that verbatim copying relies on circuits spanning several layers, and showing the page to only two of them is not enough.

\textbf{Positions.} Multiple pages are placed in order of appearance at negative positions before the sequence: with k pages of length n, page j (counting from 0) occupies positions (j$-$k)$\cdot$n to (j$-$k+1)$\cdot$n$-$1, and the newest page is closest to the conversation.

\textbf{Lifecycle.} Within one turn pages are only added, never removed; across turns they can be swapped. Pages are not written into the sequence cache: swapping out a page only removes the ability of later tokens to look back at the source text, and whatever the model has already copied into its thinking stays in the sequence.

\subsection{Page cache: decoupling encoding from position}
Under the position rule of Section 3.3, each new page shifts the positions of all earlier pages; if a page's K were stored after rotary position embedding is applied, all of them would have to be re-encoded. The server follows position-independent caching \citep{hu2024epic,li2026inferscale}: pages are encoded at \textbf{canonical positions} 0 to n$-$1, and the K and V \textbf{before} rotary position embedding are stored in the page cache; at mount time K is rotated to the target position. Attention within a page depends only on relative positions, and Gated DeltaNet layers have no positions, so this is mathematically equivalent to encoding directly at the target positions. We checked this against a single-precision CPU reference implementation on a small random-weight model: encoding at canonical positions and then rotating, compared with encoding directly at negative positions, gives a log-probability difference of 0.00000, and greedy outputs agree in 8/8 cases.

The page cache key is thus only the page content. The page cache lives in host memory with least-recently-used eviction; the same source is encoded once and reused directly across layouts and requests; a hit needs only an upload and a rotation, about 3 ms for a 1 KB page. When two requests mount the same page at different positions, both hit the cache.

\subsection{Document service}
The inference server also manages the document store. The design goal is to make one search cost much less than one decoding step, so that search can run synchronously within the generation loop.

\textbf{Storage and chunking.} Documents are stored in SQLite and split by line into blocks of at most 1 KB; overlong lines are cut at UTF-8 character boundaries.

\textbf{Inverted literal index.} Memory holds only the lowercased text of each block and an inverted table (term $\rightarrow$ numbers of the blocks containing it). Tokenization takes ASCII words as whole lowercased words, and Chinese as single characters and pairs of adjacent characters. A search scores only the blocks in which some query term appears in the inverted table; the score is the sum of the IDFs of the matched terms, doubled for blocks that contain all query terms and the whole keyword as a contiguous string; the top 3 blocks each become a page, and their source text is fetched from SQLite by block number.

\textbf{Hot updates and visible scope.} Blocks of a new document are added to the index incrementally; deleting or overwriting a document rebuilds the index from SQLite; neither requires restarting the service. A request can specify the set of documents visible to it, and search runs only within that set; \texttt{\#!检索@文档名:} restricts it further to one document. The sources stay on the server, are mounted per request, and never enter the model parameters.

\textbf{Pre-mounted pages.} Besides the model issuing instructions itself, the client can give the pages to mount directly in the request (each page with a label), or end the prompt with a complete search instruction (Section 3.2); the server then mounts them before prefill.

\textbf{Speed.} On 312 MB of sources formed by all contexts in LongBench v1 \citep{bai2024longbench} (349,000 blocks), 406 queries are searched single-threaded: mean 1.24 ms, median 0.48 ms, 99th percentile 8.35 ms; building the index takes 7.6 s, and the process uses 0.86 GB of resident memory (Apple M5 Pro). A block-by-block scan over the same sources averages 311 ms, with 141 s to build and 6.7 GB of resident memory; on a 17 MB subset the two return exactly the same top 3 blocks for 402 of the 406 queries, and all differences come from judging whole-phrase hits by whole words.

\textbf{Retrieval used in the evaluation.} The retrieval used in the evaluation (Section 6) is close to the server's but not identical; together with the server there are four variants, and each table names the one it uses: (1) the server's retrieval, described in this section; (2) the evaluation retriever, used for held-out question answering and preference-training sampling and shared by both generators: its terms are English words, dates and Chinese strings of two or more characters, matched at whole-word boundaries, with the IDF of dates and English words doubled, terms that appear in more than half of the blocks ignored, category words normalized by synonyms (for example ``business trip'', ``travel'' and ``itinerary'' all map to ``go''), a bonus when the whole keyword matches, and a bonus when a date and a category word are on the same line, taking the top 3 blocks; (3) per-question pre-mounting, used for Table 2: English identifiers and two-character Chinese strings from the question are matched as substrings with IDF weights, and the literal candidates are reranked by the generator's layer-31 hidden states, taking 4 blocks; (4) the zero-training block-scoring comparison, used for Table 9, whose literal score is the number of occurrences of the main key string in a block.

\subsection{In-place execution and the protocol guard}
\textbf{In-place execution.} Instructions are executed synchronously within the generation loop: search goes through the document service of Section 3.5, and the calculator evaluates by precedence and parentheses, returning a classified error reason for a malformed formula. The page is mounted as soon as execution finishes, and the next forward step already includes it. With speculative decoding on, the server checks the tokens accepted at each step one by one; when an instruction line is completed, it truncates at that newline, discards the drafts after it (they did not see the page), mounts the page and continues; under greedy decoding the output is then token-for-token identical to decoding without speculation.

\textbf{Protocol guard.} During decoding the server can add two protocol-level logits masks, enabled per request. First, special tokens are forbidden in the first N bytes of the thinking (N is set per request; the values used in the evaluation are given in Section 6.1), which forces the model to write the formula or keyword first and keeps it from closing the thinking right away. Second, when the previous line starts with \texttt{= } (that is, a computation result has just been copied), the next line may not start with \texttt{=}, which stops endless repetition of the form \texttt{= N}. The same masks are applied when computing log-probabilities in training (Section 4.4).

\section{Training: letting the generator use the sources}
Section 3 makes sure a page can be reached; this section answers the third question: how the model learns to read pages and to actually use the sources when they are available. We separate ability from habit. Reading a page and copying from it verbatim are mechanical abilities that SFT on synthetic data can teach; ``use the sources when they are available'' is a habit, which needs on-policy preference training on the model's own samples. Both stages train only a LoRA, and the generator's parameters stay unchanged.

\subsection{Abilities and gaps before page-reading training}
With no LoRA loaded (without training), with pages pre-mounted and thinking off, text pages can already be read: 14 of 16 questions on the private tool table and 9 of 12 on the engineering handbook are answered correctly, within 0–1 questions of the memo page-reading LoRA (Section 6.2). There are three gaps. First, pages mounted midway through thinking: when the model without training issues a search instruction in its thinking and the page is mounted midway, it does not trust the page if it is given only short question-answer examples (the code example in Section 6.2); with the memo page-reading LoRA loaded (trained only on memo pages with thinking off, see Section 6.1), the model does not read calculator pages during thinking at all: the numbers it writes with and without the page mounted are identical item by item, and when the numbers on the page are altered it writes the altered value 0/60 times. Second, unnatural text: without training, only about three-tenths of the characters of random bytes can be read out. Third, behavior: without training the model does not know that the sources are already visible, and in free generation it says ``I need to read the data first''.

Getting the model to issue instructions in its thinking also takes three prompt rules: examples must be real multi-turn conversations (example turns carry \texttt{\textless{}think\textgreater{}}), because text examples written in the system prompt make the model write instructions outside its thinking; a short piece is prefilled at the start of the thinking, namely \texttt{Given:} for calculator tasks, so that the model first lists the known quantities, and the search instruction prefix \texttt{\#!检索: } for search tasks, after which the model writes the keyword and answers from the page; and the model must not be forced to keep thinking by masking \texttt{\textless{}/think\textgreater{}}, which brings up suboptimal special tokens and garbled output.

\subsection{Stage one: page-reading SFT}
Page-reading SFT does not start from scratch. LD3's LoRA goes through four steps in order: page reading on synthetic memos (150 steps), multi-page enumeration on memos (200 steps, Section 7), page-reading SFT on calculator pages (150 steps, this section), and three rounds of preference training (Section 4.3). The first two steps use only synthetic memo pages with thinking off, and the resulting weights are called the memo page-reading LoRA (Section 6.1).

The data for this stage are synthetic. We build page-reading SFT data from arithmetic problems because the results are multi-digit numbers the model cannot compute mentally and can only copy from the page, and whether they are copied correctly can be judged exactly: 8 classes of English arithmetic problem templates, including multi-digit multiplication and division, each with 1–3 calculator calls, with pages generated on the fly. Two practices decide whether this stage succeeds (Section 6.5):

\begin{itemize}
\item \textbf{Page visibility timing matches inference.} At inference, page j is visible only after the j-th instruction line; in training, the trajectory is cut into segments at instruction lines and the forward pass runs segment by segment, so page j is visible only to tokens after the j-th instruction. If in training the page is visible from the start of the segment, the instruction line itself has already ``seen'' the page, the first-step loss is only 0.017, and the model does not learn to read the page; with segmentation, the first-step loss is 0.41.
\item \textbf{Supervise only the copied bytes.} On the synthetic templates, only the digits in the \texttt{= N} lines are supervised, and all other tokens have weight 0. Supervising the whole segment, or giving the other tokens a weight of 0.2, carries the formula shapes of the templates and examples over into real problems.
\end{itemize}
LoRA rank 8, on the q and o projections of the 16 full-attention layers, trained together with the page bias; learning rate 2e-5, 150 steps, starting from the memo page-reading LoRA. The learning rate must be low: on the readout probe (finding a \texttt{KEY:} record among 64 blocks of data, Section 6.1), after 50 steps at learning rate 3e-4, the readout ability present without training is lost (cross-entropy under teacher forcing rises from 0.43 to 4.5; teacher forcing means computing the loss position by position with the true prefix as input), while at learning rate 2e-5 the cross-entropy is already down to 0.17 after 20 steps.

\subsection{Stage two: on-policy preference training}
After page-reading SFT the model can read pages, but it does not always do so when it should: sometimes it computes mentally without asking the tool, sometimes it reuses the formula shapes of the examples, and sometimes it keeps repeating after copying the result. These are habits. The second stage uses DPO \citep{rafailov2023dpo} for preference training, with training pairs taken from the model's own samples: each pair contains a good trajectory (chosen) and a bad one (rejected), and DPO raises the probability of the former relative to the latter.

\begin{itemize}
\item \textbf{Sampling.} Real problems from the training sets, 4 samples per problem; in the first round calculation problems are sampled at temperature 0.7, and in later rounds at temperature 1.0, top-p 0.95, top-k 20. The server executes instructions and mounts pages in real time. Calculation problems come from the GSM8K \citep{cobbe2021gsm8k} training set, and text problems from memo search, the handbook and the tool table.
\item \textbf{Pairing.} chosen is a clean sample: correct answer, asked the tool, read the page correctly every time, no mental arithmetic, did not reuse the examples, ended normally. rejected is taken in priority order: ignoring the page, not asking the tool, reusing the examples, running to the length limit, wrong answer from mental arithmetic, wrong answer; for text problems: hit but fabricated, hit but said it is not there, ran to the limit, other errors. At most 2 pairs per problem.
\item \textbf{Loss.} DPO ($\beta$ = 0.1) plus 0.1 times the negative log-likelihood of chosen; the reference model is the training starting point. Trajectories are replayed exactly as they were sampled: the prompt is prefilled once without gradients, then the forward pass runs segment by segment, and page j is visible only after the j-th instruction.
\item \textbf{Iteration.} Each round starts from the current weights, uses only new pairs sampled by those weights, and trains for about 1.6 epochs. LD3's final weights come from three iterated rounds after page-reading SFT, with 76, 78 and 121 pairs, 275 pairs in total; the exception is the 22 text-problem pairs among the 76 pairs of the first round, which were sampled by the weights of the calculation-problem preference-training branch and so do not follow rule 2 (Section 4.4); in every later round the pairs were sampled by the starting weights themselves.
\end{itemize}
\subsection{Rules in training}
The following rules come from controlled comparisons (Section 6.5); the evidence follows each rule, with held-out question answering (61 questions) in parentheses:

\begin{enumerate}
\item \textbf{Training and sampling agree token for token}: the cut points of page visibility, the number and positions of pages, and the guard masks are all the same as in the sampler. This keeps the training objective consistent with inference; in our comparison, adding three consistency fixes at once changed GSM8K from 79 to 76 questions (held-out 47/61 to 51/61), both within noise.
\item \textbf{On-policy pairs}: pairs are sampled by the starting-point model itself. We observed that training from the page-reading SFT weights with pairs sampled by other weights mixed in gives 67 questions on GSM8K (46/61), while training on the same batch of new pairs from the weights that sampled them gives 78 (45/61); the two runs also differ in starting point, number of pairs and number of steps, so this conclusion is observational.
\item \textbf{Do not truncate looping rejected trajectories}: truncating a looping trajectory that ran to the limit at its first repetition suppresses the prefix that issues instructions normally, and the model learns to ``issue the instruction and never wrap up''; GSM8K is 48 questions (53/61); keeping the whole trajectory gives 76 (51/61).
\item \textbf{chosen makes no fewer tool calls than rejected}: otherwise the difference within a pair falls on ``calling tools less'', and the model learns to call tools less and merge large formulas; GSM8K is 69 questions (52/61), and 78 (53/61) after such pairs are removed.
\item \textbf{No mental arithmetic when sources are available}: \textbf{mental-arithmetic expressions} here are expressions in the thinking whose result the model writes itself without the tool; the counter is somewhat strict and also counts expressions that restate tool results. Under this rule, samples that answer correctly but contain mental-arithmetic expressions in the thinking are also used as rejected. On LD3, compared with weights trained from the same starting point on the same samples paired without this rule, mental-arithmetic expressions drop from 22 to 1 with GSM8K at 78 questions in both (held-out 49/61 versus 55/61; the numbers of pairs also differ, 26 versus 121); on Qwen3.5-9B, when such pairs make up six-tenths of the pairs, GSM8K drops from 76 to 63 questions, and it is 77 once they are removed.
\item \textbf{Do not run DPO again on the same batch of pairs on weights that have already been through DPO}: training loss and margin then look very good, but the behavior collapses (the model falls into loops after tool calls). The DPO loss and margin only measure how well the pairs are separated; judging quality requires held-out evaluation.
\end{enumerate}
\section{Implementation}
zmem has four implementations: the first three are used for training, large-sample evaluation and online serving, and the fourth for testing the mounting semantics on DeepSeek-V4-Flash.

\begin{itemize}
\item \textbf{MLX implementation} (Apple M5 Pro, 48 GB unified memory): page encoding, mounting, page-reading SFT and DPO trainers, sampling and evaluation, with 8-bit quantized LD3. With prompt-prefix caching, page-reading SFT takes 14 s/step and 32 GB.
\item \textbf{PyTorch implementation} (single RTX 6000 Ada, 48 GB): inference, sampling and DPO trainer, sharing the same 8-bit weights with MLX (bit-identical). Loading the same LoRA, GSM8K on 80 questions is 78 versus 79, and for 58 questions the outputs are byte-for-byte identical; after training with the same recipe both sides get 76, and the directional cosine between the two sides' LoRA deltas is 0.75, so they are equivalent only in behavior. All Qwen3.5-9B experiments run on this implementation.
\item \textbf{Server implementation}: our in-house Rust inference server implements the line-based triggering of Section 3.2, the page cache of Section 3.4, the document service of Section 3.5, and the in-place execution and guard of Section 3.6, with int4 weights. Strict comparison with pages is done on a small random-weight model: the log-probability difference between the CUDA implementation and the single-precision CPU reference has mean 0.004 and maximum 0.025, of the same order as earlier comparisons with pages. The server verified the page path with weights without training: when a handbook page is pre-mounted before the prompt, the model copies the real parameters from the page verbatim.
\item \textbf{DS4 implementation} (4$\times$H200, for Section 6.9): the prefix-replay client calls SGLang's token-level generation interface directly; real mounting is a patch of about 300 lines to the reference inference code released by DeepSeek \citep{deepseek2026v4flash}, changing the forward passes of the compressor, the indexer and attention so that prefill can start at any 128-aligned position, pages are encoded separately and written into slots, and unmounted slots are masked, plus a small service that holds the KV cache per session. Expert weights are converted losslessly from FP4 to FP8, because the reference code's FP4 matrix multiply takes about 400 µs per call on an H200 for a single token. The reference code runs operator by operator and decodes at about 0.18 s/token; it is used only to test the mounting semantics and says nothing about serving performance.
\end{itemize}
All evaluations in Section 6 run on the first two implementations except three items: the code example in Section 6.2 and the page cache measurement in Section 6.7 run on the server implementation with int4 weights without training, and the search speed in Section 6.7 comes from the benchmark of the server's document store. Loading and evaluating the LoRA trained in this paper on the server implementation has not been done yet (Section 7). The evaluation scripts also recognize instructions differently from the server: at each newline they check whether the recent text ends with an instruction, without requiring the instruction to start the line and without skipping tool-call segments or code blocks; the skipping rules of line-based recognition in Section 3.2 have therefore not been evaluated.

\section{Evaluation}
This section provides the evidence for the five conclusions of the introduction. Section 6.1 is the setup; Section 6.2 corresponds to conclusion 1 and tests whether generation can rely on deterministic sources, the main conclusion of this paper; Section 6.3 uses arithmetic as a controlled test of page reading and, together with Sections 6.5 and 6.6, corresponds to conclusion 3; Section 6.4 corresponds to conclusion 2; Section 6.7 corresponds to conclusion 4; Section 6.8 explains the choice of search method; Section 6.9 corresponds to conclusion 5.

\subsection{Setup}
\textbf{Models and weights.} The generator in the main experiments is LD3; the MLX and PyTorch implementations use 8-bit quantized weights and the server implementation uses int4 weights. \textbf{Without training} means only that no LoRA is loaded. LD3's LoRA lineage is: page reading on synthetic memos (150 steps) $\rightarrow$ multi-page enumeration on memos (200 steps) $\rightarrow$ page-reading SFT (calculator pages, 150 steps) $\rightarrow$ three rounds of preference training. The weights after the first two steps are called the \textbf{memo page-reading LoRA (not trained on calculator pages)}: it was trained only on synthetic memo pages with thinking off, has never seen a calculator page, and is the starting point of page-reading SFT; it is the page-reading LoRA of Table 2 and the first row of Tables 3, 5 and 6. The final weights are the result of the three rounds of preference training: a LoRA on the q and o projections of the 16 full-attention layers, plus a per-layer page bias; the page bias is initialized to 0, and in the final weights its 16 values lie between +0.0005 and +0.0043, close to 0; its effect has not been tested separately. Qwen3.5-9B is used for reproduction, with a LoRA on the q and o projections of its 8 full-attention layers and the page bias not trained. The other tables state the weights they use.

\textbf{Tasks.}

\begin{itemize}
\item Private-source question answering: a private tool table (internal command-line tools and script parameters, 17 blocks, 16 questions) and an engineering handbook (142 KB, 140 blocks, 12 questions), both our own engineering documents. Without sources the model answers only 3/16 and 0/12 correctly, which shows that it does not know this content. We also tested a standard-library function document that the model already knows (16/20 correct without sources); it is not counted toward the conclusions.
\item Arithmetic (controlled test): the first 80 questions of the GSM8K \citep{cobbe2021gsm8k} test set after shuffling with a fixed seed; the large-sample recheck uses the 400 questions after them, which do not overlap with the first 80.
\item Held-out text-source question answering: originally 62 questions, one of which (``which \texttt{tb push} parameter reads a batch of points from a JSONL file'') is the running example; it nearly duplicates the example question-answer pair in the prompt, whose answer \texttt{--points} is written in the example, so it is removed from the held-out set. That leaves 61 questions: 48 on synthetic memos (a personal memo base generated by a program, with unique keys) and 13 on the private handbook and tool table (6 handbook, 7 tool table). All LD3 held-out numbers are recomputed on these 61 questions from the per-question outputs; the per-question outputs of Qwen3.5-9B are not on this machine, so for that model we report synthetic memos separately, while the private handbook and tool table item still includes the removed question. The questions do not take part in training sampling; the handbook and tool table documents themselves do appear in training sampling (questions are split by odd and even index), and the memo base is generated separately but shares a small amount of vocabulary with the training base (the facts of 6 of the 48 questions appeared on pages during training sampling).
\item Readout probe: 64 KB of data cut into 64 blocks of 1 KB, one of which hides \texttt{KEY:} plus 8 printable bytes at a random position; the question asks for the output of grep; 40 questions are held out.
\end{itemize}
\textbf{Evaluation protocol.} Greedy decoding. Thinking is on for arithmetic and held-out question answering (low thinking effort for arithmetic) and off for private-source question answering, the readout probe and multi-turn source-based question answering. Prefill at the start of the thinking: \texttt{Given:} for arithmetic and the search instruction prefix \texttt{\#!检索: } for held-out question answering. Protocol guard: special tokens are forbidden in the first 40 bytes for arithmetic and the first 20 bytes for held-out question answering; arithmetic also forbids a line starting with \texttt{=} after a \texttt{= } line. Circuit breakers apply only to arithmetic: a question stops when it exceeds 12 instructions, repeats a formula, or takes more than 300 s, and is counted as running to the limit. Held-out question answering allows at most 3 searches and 400 generated bytes per trajectory; arithmetic allows at most 2,000 generated bytes. Retrieval: the evaluation retriever for held-out question answering, per-question pre-mounting for Table 2, and the zero-training block-scoring comparison for Table 9 (all in Section 3.5); the other tables use no retrieval, with arithmetic using the calculator and the readout probe and multi-turn question answering mounting the block that contains the answer directly. ``Reads the page correctly'' on GSM8K means that the first number the model writes after the instruction equals the server's result. LD3 results all come from one training run and one greedy evaluation; on 80 questions about $\pm$3 questions is noise, and the 95\% confidence half-width on 400 questions is about $\pm$2.2 percentage points. The final weights were selected from more than ten training variants on the same GSM8K 80 questions and held-out set, and the final weights of Qwen3.5-9B were selected the same way. The numbers in the tables are therefore the best values after selection; intervals over more questions and repeated training runs have not been measured (Section 7).

\subsection{Relying on deterministic sources: new knowledge and hidden knowledge}
This section tests whether, for knowledge the model does not have, generation becomes accurate when sources are available to read. Table 2 is private-source question answering with pages pre-mounted per question and thinking off: a literal search with the question, reranked with the generator's hidden states, selects 4 blocks to mount (the retriever is described in Section 3.5, and block selection methods are compared in Section 6.8); the model issues no instructions itself. Without sources, the model answers 3/16 on the tool table and 0/12 on the handbook, and all the wrong answers are confident fabrications that invent nonexistent command options and parameters (the handbook row comes from an earlier run of the same script with a different block-selection version, which does not affect the no-source arm). The running-example question (which \texttt{tb push} parameter reads a batch of points from a JSONL file) is in this set: without sources the model answers \texttt{--from-jsonl}, a parameter the tool does not have; with the tool-table page mounted it answers \texttt{--points}. With source pages mounted the model answers 15/16 and 9/12, within 0–1 questions of putting the source text of the same blocks in context (15/16, 10/12), with prompts 10–14 times shorter. The page-reading LoRA in the table is the memo page-reading LoRA, which has never seen these two documents; entirely without training the model answers 14/16 and 9/12.

\begin{table}[htbp]
\centering
\footnotesize
\caption{Private-source question answering (4 pages pre-mounted per question, thinking off; retriever: per-question pre-mounting). All columns except ``without training'' load the memo page-reading LoRA. Prompt tokens are mounted pages / source text in context.}
\label{tab:private-en}
\begin{adjustbox}{max width=\textwidth}
\setlength{\tabcolsep}{3.5pt}
\begin{tabular}{lrrrrrrr}
\toprule
Source & Questions & No sources & Source text in context & zmem (without training) & zmem (memo page-reading LoRA) & Block selection hit & Prompt tokens \\
\midrule
Private tool table & 16 & 3 & 15 & 14 & 15 & 16/16 & 410 / 4,325 \\
Engineering handbook & 12 & 0 & 10 & 9 & 9 & 10/12 & 326 / 4,463 \\
\bottomrule
\end{tabular}
\end{adjustbox}
\end{table}
On the handbook, block selection missed the block containing the answer for 2 questions. On sources of this kind, whether an answer is right depends mainly on whether block selection hits, not on the model's own knowledge.

When the model issues search instructions itself in its thinking, it relies on the sources as well. Here the search instruction prefix \texttt{\#!检索: } is prefilled at the start of the thinking, the model writes the keyword, the server searches and mounts the page, and the model answers from the page. The final weights answer 55 of the 61 held-out questions correctly: 44/48 on synthetic memos and 11/13 on the private handbook and tool table (handbook 6/6, tool table 5/7), and on no question did the model still answer ``资料里没有'' (``not in the sources'') after the search hit. Comparisons across training stages are in Section 6.5.

A code example shows the same effect, and also the difference between pre-mounting and mounting midway without training. It runs on the server implementation with int4 weights without training. We invented an internal messaging library the model cannot have seen and asked LD3 to write a function with it. Without sources, the model admits it has no documentation and guesses from common patterns, getting 3 of 4 interface names wrong; when the server mounts the library's handbook page before prefill, the model first copies the three function signatures from the page into its thinking, and the code it writes gets the connect, publish and close calls and their parameters all correct. When instead the model issues the search instruction itself midway through its thinking, the page is mounted, yet the model writes three search instructions in a row and stops without writing any code; only after the examples are replaced with one of the same kind of task (search, then write code from the page) does the model trust the page.

\subsection{Controlled test: copying digits verbatim from the page (GSM8K)}
The computation itself is not hard; this section uses it as a controlled test. The calculator's results are numbers the model cannot compute mentally and can only copy verbatim from the page, and right or wrong can be judged exactly, so the test isolates the ability to read the page. On GSM8K, the model issues calculator instructions itself in its thinking, and the server evaluates them exactly. Table 3 compares four approaches. ``Post-equals injection'' is a comparison that writes the result into the context: whenever the server sees ``expression ='' in the generation stream, it writes the program's result into the sequence as text.

\begin{table}[htbp]
\centering
\footnotesize
\caption{GSM8K, 80 questions (thinking on, no retrieval). Bytes and seconds are per-question averages.}
\label{tab:gsm-en}
\begin{adjustbox}{max width=\textwidth}
\setlength{\tabcolsep}{3.5pt}
\begin{tabular}{lrlrrr}
\toprule
Approach & Correct/80 & Reads page correctly & Mental-arithmetic expressions & Bytes & Seconds \\
\midrule
No tools & 78 &---&---& 610 & 69 \\
Post-equals injection (result in context) & 77 &---&---& 623 & 69 \\
zmem, memo page-reading LoRA (not trained on calculator pages) & 67 & Does not read page & 64 & 238 & 39 \\
zmem, final weights & 78 & 193/194 & 1 & 281 & 39 \\
\bottomrule
\end{tabular}
\end{adjustbox}
\end{table}
The final weights answer 78 questions correctly, on par with using no tools; in 193 of 194 instructions the result is copied correctly from the page; only 1 mental-arithmetic expression remains in the thinking; output bytes are 46\% of those without tools, and time is 57\%. The no-tools baseline on these 80 questions is already high (97.5\%), and the remaining errors lie in reading the problem and setting up formulas, not in arithmetic: the 292 interventions of post-equals injection did not correct a single step. What this test shows, then, is that after training the model can issue instructions in its thinking, copy new numbers verbatim from the page and carry them forward, with no loss in score and shorter output; raising the arithmetic score is not its aim. On the 400 questions after them (PyTorch implementation), the weights one round before the final weights (round two) answer 381 correctly (95.2\%), and the round-three weights of another iteration branch (sharing round one with the final weights and then taking two rounds of their own) answer 378, a difference within noise (McNemar test p$\approx$0.51). The final weights and the no-tools baseline have not been measured on these 400 questions.

\subsection{Mounting method: who encodes, and how many layers}
Table 4 compares page encoding and mounting methods on the readout probe. During evaluation the correct block is forced into the mounted set, so only readout is measured; ``all 8 bytes correct'' counts a question as correct when all 8 bytes of the payload are correct.

\begin{table}[htbp]
\centering
\footnotesize
\caption{Readout probe (40 questions, thinking off, the correct block always mounted, no retrieval).}
\label{tab:mount-en}
\begin{adjustbox}{max width=\textwidth}
\setlength{\tabcolsep}{3.5pt}
\begin{tabular}{llll}
\toprule
Encoder & Mounted layers & Training & All 8 bytes correct \\
\midrule
External encoder (10M parameters) & 2 layers & Encoder and projection, 240 steps & 0/40 \\
The generator itself & 2 layers & LoRA, learning rate 3e-4, 240 steps & 0/40 \\
The generator itself & All 16 layers & Without training, forced to start with \texttt{KEY:} & 12/40 \\
The generator itself & All 16 layers & LoRA, learning rate 3e-4 & Readout lost (CE 0.43$\rightarrow$4.5) \\
The generator itself & All 16 layers & LoRA, learning rate 2e-5, 120 steps & \textbf{40/40} \\
(Comparison) Source text in context &---& Without training, forced to start with \texttt{KEY:} & 35/40 \\
\bottomrule
\end{tabular}
\end{adjustbox}
\end{table}
With all full-attention layers mounted, 12/40 can be read out without training (30\% of payload characters), and a small LoRA raises this to 40/40. With the external encoder mounted, nothing can be read; but it was tested only on two layers, and the generator's own encoding mounted on only two layers also reads nothing, so these comparisons are not sufficient to isolate the role of the encoder. The layer side has a confounder too: the two-layer arm used learning rate 3e-4, and this learning rate also destroys readout on 16 layers; readout without training on two layers was not measured. Without training, in free generation the model answers ``I need to read the data first'', and the ability only shows once the output is forced to start with \texttt{KEY:}; this is a behavioral gap, not an ability gap. With the weights of the 40/40 arm, inserting 3 turns of unrelated conversation (297 tokens in total) before the data command still gives 40/40 when the correct block is forced to be mounted.

\subsection{The role of each training stage}
This section uses three sets of comparisons to examine what each of the two training stages of Section 4 does: an ablation of page-reading SFT, a comparison of the preference-training stages, and single-factor comparisons for the training rules.

\textbf{Ablation of page-reading SFT.} Table 5 is a teacher-forcing comparison on GSM8K trajectories: the same batch of 94 instructions, 60 of whose results are new numbers that never appeared in the thinking and can only be read from the page; a \textbf{tampered page} adds 7 to the number on the page, and only when the model writes the tampered number (copies the tampered value) is it really reading the page. The \textbf{offset header} in the table is an early page format: no role wrapper, only one line of text before the page body giving the data number, byte offset and length; reference is the role wrapper of Section 3.3.

\begin{table}[htbp]
\centering
\footnotesize
\caption{Ablation of page-reading SFT (teacher forcing, 60 new-number items; no retrieval). The first row is the memo page-reading LoRA (not trained on calculator pages).}
\label{tab:readsft-en}
\begin{adjustbox}{max width=\textwidth}
\setlength{\tabcolsep}{3.5pt}
\begin{tabular}{llllrrrr}
\toprule
Version & Supervision & Page visible & Wrapper & Steps & No page & Page & Tampered copied \\
\midrule
Memo page-reading LoRA &---&---&---&---& 47 & 47 & 0 \\
A & Whole segment & From segment start & Offset header & 200 & 44 & 57 & 12 \\
B & \texttt{= N} lines only & From segment start & Offset header & 120 & 46 & 49 & 1 \\
C (adopted) & \texttt{= N} lines only & Per instruction & reference & 150 & 35 & 60 & 39 \\
D & \texttt{= N} lines + next 16 bytes at 1.0, rest at 0.2 & Per instruction & reference & 150 & 27 & 59 & 36 \\
\bottomrule
\end{tabular}
\end{adjustbox}
\end{table}
With the memo page-reading LoRA, the numbers written with and without the page mounted are identical item by item, and the tampered value is copied 0 times: the 47 items that look correct are all mental arithmetic. After C the tampered value is copied 39 times, and the model starts to trust the page. Between B and C, the wrapper and the number of steps differ as well as page visibility timing, but B's first-step loss is only 0.017, which shows that when the page is visible from the start of the segment the model can predict the \texttt{= N} lines without reading the page. Supervising the whole segment (A) or giving the other tokens a weight of 0.2 (D) both carry the formula shapes of the synthetic templates and examples into real GSM8K problems. When the same results are put into the context as text, the model copies 30/30 correctly and copies the tampered value 24/30, which shows that the way the results are organized is not the problem; what is missing is training for the page pathway.

\textbf{Preference training.} Table 6 gives the results of each stage on GSM8K 80 questions and held-out question answering 61 questions. Both kinds of preference training start from the page-reading SFT weights and are two parallel branches: one uses only one round of calculation-problem pairs (54 pairs), and the other mixes in text-problem pairs and iterates three rounds as in Section 4.3; the latter gives the final weights.

\begin{table}[htbp]
\centering
\footnotesize
\caption{Training stages (GSM8K 80 questions, thinking on, no retrieval; held-out question answering 61 questions, thinking on, evaluation retriever).}
\label{tab:stages-en}
\begin{adjustbox}{max width=\textwidth}
\setlength{\tabcolsep}{3.5pt}
\begin{tabular}{lrlrrl}
\toprule
Weights & GSM8K & Reads page correctly & Mental-arithmetic expressions & Bytes & Held-out QA \\
\midrule
Memo page-reading LoRA (not trained on calculator pages) & 67 & Does not read page & 64 & 238 & Not measured \\
Page-reading SFT & 71 & 102/103 & 70 & 282 & Not measured \\
Page-reading SFT $\rightarrow$ calculation-problem preference training (one round) & 74 & 151/155 & 14 & 290 & 48/61 \\
Page-reading SFT $\rightarrow$ mixed preference training (three iterated rounds, final) & 78 & 193/194 & 1 & 281 & 55/61 \\
\bottomrule
\end{tabular}
\end{adjustbox}
\end{table}
After page-reading SFT, 102 of 103 page reads are correct, but only 71 answers are correct, with the errors in setting up formulas and reusing the examples. In the branch that uses only calculation-problem pairs, the mental-arithmetic score without the page mounted recovers from 35/60 to 44/60, restoring the reasoning ability that page-reading SFT had weakened; copying of the tampered value drops from 39 to 14, that is, when the page conflicts with its own result, this branch tends to trust itself. The tampered-page test of the final weights has not been measured. This branch scores 48/61 on held-out question answering; it had earlier been through memo page reading and multi-page enumeration (Section 4.2), and held-out question answering of the page-reading SFT weights has not been measured, so this score cannot be attributed to training on calculator pages.

\textbf{Comparisons for the rules.} Rules 1, 3 and 4 of Section 4.4 each have a single-factor comparison (same starting point, same pair source), while the comparisons for rules 2 and 5 differ in other respects as well. On GSM8K the effect of rules 3 and 4 is visible: 48 questions when looping rejected trajectories are truncated, 76 when they are not; 69 questions with pairs whose chosen calls tools less, 78 after those pairs are removed. On held-out question answering the same weights differ by at most 4 questions and in no consistent direction: 53/61 versus 51/61 for rule 3, 52/61 versus 53/61 for rule 4, 47/61 versus 51/61 for rule 1, and 46/61 versus 45/61 for rule 2. The effect of these rules is visible only on the arithmetic task.

\textbf{Position and general ability.} The trained page-reading ability is insensitive to page position: with the page-reading SFT weights, placing pages before the sequence or right after the end of the prompt gives page reading of 60/60 versus 59/60. Without pages mounted, the model differs only by one small LoRA: with the LoRA trained on the readout probe resident, a 30-question general-ability probe gives 29/30, versus 30/30 for the original model (sampling at temperature 0.6); the general ability of the final weights has not been measured.

\subsection{Reproduction on Qwen3.5-9B}
Qwen3.5-9B is a general model with a BPE vocabulary, with pages mounted on its 8 full-attention layers. Training follows the same framework (page-reading SFT plus on-policy preference training), with four differences in detail: the page-reading SFT data are 60\% calculator and 40\% memo search, and supervision covers the lines that copy page content and the final answer; the page bias is not trained; the sampling temperature is 0.7; and preference training does not use rule 5 (with it, GSM8K drops from 76 to 63, see Section 4.4). Table 7 gives the results. Without training, the 9B model does not trust pages mounted during its thinking, consistent with LD3's behavior on calculator pages: 0/48 on synthetic memos, and in 57 of all 62 questions it answers ``资料里没有'' (``not in the sources''). After 200 steps of page-reading SFT (under 5 minutes) it gets 34/48 on synthetic memos and 42/48 after preference training, while GSM8K rises from 66 to 77.

\begin{table}[htbp]
\centering
\footnotesize
\caption{Qwen3.5-9B (held-out question answering with thinking on and the evaluation retriever; GSM8K 80 questions, thinking on, no retrieval). The private handbook and tool table column includes the tb push question (14 questions in total); its per-question outputs are not on this machine, so it could not be removed.}
\label{tab:q9-en}
\begin{adjustbox}{max width=\textwidth}
\setlength{\tabcolsep}{3.5pt}
\begin{tabular}{lrrrr}
\toprule
Weights & Synthetic memos & Private handbook and tool table (incl. tb push question) & GSM8K & Mental-arithmetic expressions \\
\midrule
Without training & 0/48 & 1/14 & 66 & 195 \\
No tools (thinking only) &---&---& 74 & 785 \\
Page-reading SFT & 34/48 & 4/14 & 76 & 44 \\
Page-reading SFT $\rightarrow$ preference training & 42/48 & 5/14 & 77 & 60 \\
\bottomrule
\end{tabular}
\end{adjustbox}
\end{table}
On the Qwen3.5-9B handbook and private tool table questions (28 in total, 14 of them in the held-out set, including the tb push question), we separated three sources of lost points. When the block containing the answer is put directly into the context, the answer appears in the thinking for 27/28 (judged on the answer after \texttt{\textless{}/think\textgreater{}} it is only 3/28, because the English thinking runs too long and is cut off); skipping search and mounting the block containing the answer directly gives 19/28; for the 14 held-out questions going through the full process (issuing search instructions itself), it gives 5/14. Half of the gap lies in keywords (English identifiers are translated into Chinese, and the search finds nothing), and half in reading dense documents.

\subsection{Overhead: context and latency}
This section measures three kinds of overhead: context and prefill in multi-turn conversation (MLX implementation), time to first token on a page cache hit (server implementation), and the latency of a single search (the server's document store). The three come from different implementations and hardware and are reported separately.

\textbf{Multi-turn source-based question answering.} 3 memo bases, 8 turns each (Table 8); each turn mounts the block containing the answer directly, without retrieval. With the source text in context, each turn prefills about 1,170 tokens, growing slower turn by turn within 2.7–2.9 s as the conversation lengthens, and after 8 turns the sequence KV has 9,494 positions, about 622 MB; with zmem each turn prefills about 150 tokens at a constant 0.49 s, after 8 turns the sequence KV has 1,350 positions, about 88 MB, and decoding is 14\% faster. Both answer 24/24 correctly.

\begin{table}[htbp]
\centering
\footnotesize
\caption{Overhead of multi-turn source-based question answering (LD3 8-bit, MLX implementation, Apple M5 Pro, 8 turns, thinking off, no retrieval). Correct answers are summed over the 3 memo bases; the other rows are for the first base, and the other two bases differ from it by at most 4\%.}
\label{tab:ctx-en}
\begin{adjustbox}{max width=\textwidth}
\setlength{\tabcolsep}{3.5pt}
\begin{tabular}{lll}
\toprule
Metric & Source text in context & zmem \\
\midrule
Correct & 24/24 & 24/24 \\
Prefill per turn & About 1,170 tokens, 2.7–2.9 s & About 150 tokens, 0.49 s \\
Sequence KV after 8 turns & 622 MB & 88 MB \\
Page encoding &---& Cold 2.33 s / block, cache hit 0 \\
Prefill + cold encoding over 8 turns & 22.3 s & 3.9 s + 16.3 s = 20.2 s \\
Page cache &---& About 71 MB per 1 KB block, 7 blocks in total, 495 MB \\
\bottomrule
\end{tabular}
\end{adjustbox}
\end{table}
The K/V of a page is as large as that of the same source text in context: a 1 KB block (including the wrapper and padding) takes about 71 MB over 16 layers. What zmem saves is not page storage but the repeated prefill in every turn and the sequence length; pages live in the page cache and are shared across turns and requests. On first access to a block of sources, encoding the page costs about as much as prefilling the source text: a cold block takes 2.33 s to encode, 7 of the 8 turns of the first base hit cold blocks, cold encoding totals 16.3 s, and with prefill the total is 20.2 s, against 22.3 s of prefill with the source text in context. Mounting a page is much cheaper than prefill only on a page cache hit, and the gain grows with reuse and long conversations.

\textbf{Page cache.} On the server implementation (int4 weights, without training, single RTX 6000 Ada), the second request for the same two pages hits the page cache, and time to first token drops from 2,037 ms to 228 ms.

\textbf{Document service.} The search of Section 3.5 averages 1.24 ms over 312 MB of sources (Apple M5 Pro, single-threaded), much less than one decoding step, so it can run synchronously within the generation loop; the cost of synchronous execution is discussed in Section 7. An end-to-end latency comparison with ``tool call plus client round trip'' has not been measured.

\subsection{Retrieval: literal and dense}
We compared three block-scoring methods without training: literal matching (the number of occurrences of the main key string in a block), cosine similarity of the generator's layer-31 hidden states (maximum over tokens), and attention K$\cdot$Q at layer 47 (Table 9). On the readout probe, literal matching gets 20/20, hidden states 19/20 and K$\cdot$Q 4/20; on the memo base with unique keys (single-precision scoring, ties counted at the worst rank), literal matching gets 36/36, hidden states and K$\cdot$Q both 0/36, and an equal-weight merge of the three only 5/36.

\begin{table}[htbp]
\centering
\footnotesize
\caption{Block scoring without training (top-1 hits; retriever: zero-training block-scoring comparison).}
\label{tab:retr-en}
\begin{adjustbox}{max width=\textwidth}
\setlength{\tabcolsep}{3.5pt}
\begin{tabular}{lrrrr}
\toprule
Task & Literal & Hidden-state cosine & Attention K$\cdot$Q & Equal-weight merge of the three \\
\midrule
Readout probe (20 questions) & 20 & 19 & 4 & 12 \\
Memos, unique keys (36 questions) & 36 & 0 & 0 & 5 \\
\bottomrule
\end{tabular}
\end{adjustbox}
\end{table}
zmem's retrieval is therefore primarily literal; the per-question pre-mounted pages of Section 6.2 are reranked with hidden states within the literal candidates, and latent-tool search uses literal matching only. This conclusion applies only to scoring without training that uses the generator's hidden states directly; LatentRAG does dense retrieval with trained latent tokens \citep{zheng2026latentrag}, a setting different from ours. A comparison with a conventional dense retriever (embedding model) has not been measured.

\subsection{Transfer without training to a large compressed-KV model}
Both earlier generators needed page-reading training before they would trust a page mounted in the middle of their thinking (Sections 6.2 and 6.6). This section tests whether a larger model can use zmem without any training, and shows how pages are mounted on a different attention structure. The model is DeepSeek-V4-Flash-Vision-Exp \citep{deepseek2026v4flash} (DS4 below; text input only), with no LoRA loaded.

\textbf{Mounting pages on compressed KV.} DS4 has 43 layers with MoE feed-forward blocks (256 routed experts per layer, 6 active per token). Each layer's attention combines a 128-token sliding window with a compressed KV: the first 2 layers have only the window; of the other 41 layers, 21 compress every 4 tokens into one entry and use an indexer to select the top 512 entries for each query (CSA layers below), and 20 compress every 128 tokens into one entry and attend to all of them (HCA layers below). Tokens outside the window are seen only through their compressed entries. On DS4, mounting a page therefore means writing the page's compressed entries in every layer (the 4:1 entries and indexer keys of CSA layers, the 128:1 entries of HCA layers) into reserved slots before the conversation. Pages are padded to a multiple of 128 tokens and right-aligned against the conversation, the newest page closest to it; each page is encoded by its own forward pass, sees only itself, and receives rotary position embedding at its absolute position; unmounted slots are masked in CSA selection and HCA attention; the window holds conversation tokens only and never reaches into the page region. When a page is mounted in the middle of the thinking, tokens already written are not recomputed: their K/V contain nothing of the page and only later tokens see it, the same mounting semantics as on LD3. Unlike Section 3.4, DS4's indexer keys go through a Hadamard rotation and FP4 quantization after the position embedding, so they cannot be encoded at canonical positions and rotated later; when a page moves we re-encode it at its new position. The mounting is implemented as a patch to the reference inference code released by DeepSeek (Section 5).

\textbf{Prefix replay.} Before implementing real mounting we approximated it on SGLang with prefix replay: pages are placed as tokens between BOS and the conversation (padding and order as above), and after each mount the whole ``BOS, pages, conversation, thinking written so far'' is prefilled again before generation continues. During replay the thinking already written also sees the page, so for pages mounted mid-thinking the score is an upper bound; for pre-mounted pages, prefix replay differs from real mounting only in whether pages are encoded separately and whether the window at the start of the conversation sees the raw page tokens. Placing the pages before or after BOS gives the same scores (private tool table 16/16, engineering handbook 9/12, held-out question answering 53/61).

\textbf{Setup.} Questions, retriever and page content format are the same as for LD3 (Section 6.1), with prompts rendered in DS4's chat template; greedy decoding; held-out question answering and arithmetic use thinking (high effort), while private-source question answering and the multi-page and multi-turn tests do not. Instructions are triggered by line: generation stops at any token containing a newline (851 tokens in the vocabulary) and the line just finished is checked; the tokens the model generated are appended back as they are, without re-tokenization. There are three baselines: source text in context; results written into the thinking, i.e. the page text inserted into the thinking stream as text; and DS4 native tool calls, i.e. a tool call issued in its chat template, the tool result written back into the dialogue as a message, and a new round of thinking. Prefix replay and the baselines run on SGLang (4$\times$H200, official FP8/FP4 weights, Table 10); real mounting runs on the reference implementation (4$\times$H200, expert weights converted losslessly from FP4 to FP8, Table 11). The two implementations follow different numerical paths and their greedy outputs for the same prompt start to differ in wording after a few dozen tokens, so we report them in separate tables and compare only within a table.

\begin{table}[htbp]
\centering
\footnotesize
\caption{DS4 without training, SGLang implementation (greedy; held-out question answering and GSM8K with high-effort thinking). Parentheses give the average number of tokens written into the dialogue sequence per question (prompt included).}
\label{tab:ds4sg-en}
\begin{adjustbox}{max width=\textwidth}
\setlength{\tabcolsep}{3.5pt}
\begin{tabular}{lllrrl}
\toprule
Task & No sources & Source text in context & Results written into thinking & Native tool calls & zmem (prefix replay) \\
\midrule
Private tool table, 4 pages pre-mounted (16) & 4 (83) & 16 (1,392) &---&---& 16 (106) \\
Engineering handbook, 4 pages pre-mounted (12) & 0 (66) & 9 (1,667) &---&---& 9 (89) \\
Held-out question answering, search during thinking (61) &---&---& 13 & 56 & 53 \\
GSM8K, calculation during thinking (80) & 79 (no tools) &---& 78 & 79 & 78 \\
\bottomrule
\end{tabular}
\end{adjustbox}
\end{table}
\textbf{Pages usable without training.} In Table 10, DS4 without training reads pre-mounted pages and also issues search instructions in its thinking, reads the pages mounted mid-thinking and answers from them: on the private tool table and the engineering handbook it matches source text in context while writing 13–19 times fewer tokens into the dialogue sequence; on held-out question answering it scores 53/61, all 8 errors are questions whose retrieval missed the block with the answer, all 53 hits are answered correctly, and no hit is answered with ``资料里没有''. On GSM8K the model copies every calculation result from the page (85/85) and scores the same as without tools. This differs from LD3 and Qwen3.5-9B, which without training do not trust pages mounted mid-thinking; our guess is that a stronger model follows the protocol in the few-shot examples more faithfully, but we did not test this separately.

\textbf{Compared with tool calls.} Native tool calls are a protocol DS4 was trained on; they score 56/61 on held-out question answering, 3 more than prefix replay and within the noise of 61 questions. The difference is cost: tool results add about 870 tokens per question to the dialogue history, while with prefix replay the model writes only 53 tokens per question. Writing the result text into the thinking is worst at 13/61: once the text is in the thinking stream the model keeps restating the sources, and 43 of 61 questions run to the length limit. On GSM8K all four methods score 78–79, so this controlled test does not separate them.

\textbf{Many pages and many turns.} Under prefix replay, the dialogue sequence does not grow with the number of pages: with the answer page first, in the middle or last among 1, 4, 16 or 32 pages, mounted pages score 30/30, 89/90, 90/90 and 89/90 with the dialogue sequence fixed at 67 tokens; source text in context answers everything while its sequence grows from 404 to 10,935 tokens; with no sources the score is 0/30. In 8 turns of source-based question answering, keeping the source text in the history scores 24/24 with a 2,992-token sequence at turn 8; mounting only the current turn's pages scores 23/24 with a 425-token sequence.

\textbf{Real mounting.} Table 11 gives the results on the reference implementation. Without pages, the greedy outputs of the reference implementation and SGLang agree on the first 20-odd tokens (median) and then begin to differ in wording; prefix replay on the same implementation also scores 53/61 on held-out question answering, the same as on SGLang. With pre-mounted pages, real mounting matches source text in context: 15/16 on the private tool table (16/16 with source text) and 10/12 on the engineering handbook (9/12); on the one tool-table question it misses, the model restates the data-description line from the user message and stops; with a shared lead-in prepended to each page (Table 12) the scores are 15/16 and 11/12. With calculator pages mounted mid-thinking, the thinking already written is not recomputed, and the model reads 91 of 92 pages correctly and scores 79/80 on GSM8K, the same as prefix replay.

\begin{table}[htbp]
\centering
\footnotesize
\caption{DS4 without training, reference implementation (greedy; held-out question answering and GSM8K with high-effort thinking). Real mounting encodes each page separately and does not recompute tokens already written; parentheses give the score after improving how pages are encoded: a shared lead-in before each page for pre-mounted pages, and the pages from one search encoded together with a shared lead-in for held-out question answering (Table 12).}
\label{tab:ds4kv-en}
\begin{adjustbox}{max width=\textwidth}
\setlength{\tabcolsep}{3.5pt}
\begin{tabular}{lrrrl}
\toprule
Task & No sources & Source text in context & Prefix replay & Real mounting \\
\midrule
Private tool table, 4 pages pre-mounted (16) & 2 & 16 &---& 15 (15) \\
Engineering handbook, 4 pages pre-mounted (12) & 1 & 9 &---& 10 (11) \\
Held-out question answering, search during thinking (61) &---&---& 53 & 37 (47) \\
GSM8K, calculation during thinking (80) &---&---&---& 79 \\
\bottomrule
\end{tabular}
\end{adjustbox}
\end{table}
With search pages mounted mid-thinking the gap is large: real mounting with each page encoded separately answers 37/61 on held-out question answering, against 53/61 for prefix replay on the same implementation. Of the 52 questions whose retrieval hit the block with the answer, real mounting answers only 37; in 14 of the other 15, the model writes, in the page's format, a ``资料页:'' (``source page:'') line that does not exist on the page, typically with the date and flight number right and the city or name taken from another line of the page. Table 12 separates the causes with a set of controls, all on the same implementation and the same questions; ``full recomputation'' means that after each mount the dialogue and the thinking written so far are prefilled again, so that the thinking already written also sees the page.

\begin{table}[htbp]
\centering
\footnotesize
\caption{Breaking down the drop under real mounting (DS4 without training, reference implementation, held-out question answering, 61 questions, high-effort thinking).}
\label{tab:ds4diag-en}
\begin{adjustbox}{max width=\textwidth}
\setlength{\tabcolsep}{3.5pt}
\begin{tabular}{lllr}
\toprule
Page encoding & Page position & After mounting & Correct \\
\midrule
Each page separately & End of the slot region & No recomputation (real mounting) & 37 \\
Each page separately, with a shared lead-in & End of the slot region & No recomputation & 43 \\
Pages from one search encoded together & End of the slot region & No recomputation & 42 \\
Encoded together, with a shared lead-in & End of the slot region & No recomputation & 47 \\
Each page separately, shared lead-in also mounted once as a common start & End of the slot region & No recomputation & 42 \\
Encoded together, shared lead-in also mounted once as a common start & End of the slot region & No recomputation & 45 \\
Each page separately & End of the slot region & Full recomputation & 43 \\
Each page separately & From position 0 & Full recomputation & 43 \\
Pages from one search encoded together & From position 0 & Full recomputation & 53 \\
(Control) prefix replay, pages as tokens in the sequence & From position 0 & Full recomputation & 53 \\
\bottomrule
\end{tabular}
\end{adjustbox}
\end{table}
Table 12 supports three conclusions. First, the absolute position of the pages does not change the result (43 against 43), so the drop does not come from the position embedding. Second, how pages are encoded matters a great deal. When several pages are encoded separately, each one starts as if it were the beginning of a sequence; prepending a shared lead-in to each page (BOS plus one line of description, padded to 128 tokens, encoded together with the page while only the page's own entries are mounted), or encoding the pages from one search together, each recovers 5–6 questions, and using both gives 47; under full recomputation, encoding the pages together returns all the way to 53. With the shared lead-in each page is still encoded independently and can be reused and swapped on its own; encoding pages together makes one search result the unit of reuse. Third, the thinking already written not seeing the page has a cost too: with pages encoded together, full recomputation and no recomputation differ by 11 questions (53 against 42). Calculator pages are not affected by any of this, possibly because a calculator page holds a single result that corresponds one to one with the instruction line just written; a search page holds many similar lines (a 1 KB memo block contains a dozen or so dated records), and when only later tokens read the compressed entries, the model without training easily picks the wrong line. This is exactly the situation that LD3's page-reading SFT trains for by keeping ``the visibility timing of pages consistent with inference'' (Section 4.2); whether a similar stretch of page-reading training closes the remaining gap on DS4 has not been tested.

\textbf{Real mounting with many pages, many turns and enumeration.} With more pages, how pages are encoded matters even more. On the first 10 lookup groups (each with the answer page first, in the middle and last once), with each page encoded separately, 1 and 4 mounted pages are all answered correctly (10/10, 30/30), 16 pages give 18/30 and 32 pages 9/30; with a shared lead-in before each page and the lead-in entries of the leftmost page also mounted as a common start for all pages, 16 pages give 25/30 and 32 pages 20/30; with all pages encoded together, both 16 and 32 pages give 30/30, the same as source text in context on the same implementation, and the dialogue sequence stays at 67 tokens. When one key has several records that must all be listed (13.6 pages on average), separate encoding gets every record exactly right in 0/28 questions, with per-record recall 0.15 and 152 extra records; with a shared lead-in also mounted as a common start it is still 0/28 (recall 0.09); with all pages encoded together it is 11/28 (recall 0.89, 51 extra records); source text in context gives 18/28. In 8 turns of source-based question answering (1 page per turn), mounting only the current turn's page scores 22/24 and accumulating pages 20/24, against 24/24 with the source text kept in the history. On private-source question answering, prefilling the question first and mounting the pages afterwards (so the question tokens do not see the pages) gives 12/16 on the private tool table and 8/12 on the engineering handbook, 2–3 questions below mounting the pages before the question.

Taken together, for DS4 without training, real mounting matches source text in context when pages see one another and are mounted early (so the question and the thinking written so far have seen them); encoding pages separately, or mounting them after the question and the thinking, costs accuracy, and more pages cost more. Encoding pages separately has the advantage that each page can be reused and swapped on its own; keeping that on DS4 calls for a stretch of page-reading training that adapts the model to separately encoded pages mounted mid-generation (the kind of training Section 4.2 does on LD3), which has not been done.

\textbf{Page size.} On DS4 the compressed entries of one page token total 6,880 bytes (41 compressed layers, bf16, computed from the cache tensor shapes), about 6.9 MB for a 1,000-token page. On DS4 an ordinary dialogue token outside the window occupies exactly the same compressed entries over its lifetime, so on this structure pages do not save KV storage compared with source text in context; what they save is dialogue sequence length, repeated prefill across turns and requests, and they add the ability to swap pages. This agrees with the conclusion on LD3 in Section 6.7: a page's K/V is as large as the same text, and the benefit comes from reuse.

\textbf{Weaknesses.} Under prefix replay (the implementation of Table 10), two results are worse than source text in context. First, when one key has several records and all of them must be listed, mounted pages get every record exactly right in 12/28 questions against 19/28 for source text in context; per-record recall is close (0.94 against 0.96), and the gap is in extra records that do not belong to the key (14 against 6). Second, when a page conflicts with the model's own judgment, the model mostly trusts itself: with 7 added to every calculator result, it writes the tampered value in 30 of 90 page reads and the true value in 60, and GSM8K drops to 52/80. For search over new and hidden knowledge the model has no answer of its own to fall back on and can only rely on the page (4/16 and 0/12 with no sources in Table 10).

\section{Limitations and Future Work}
This section lists the limits of the current evidence and what it does not yet cover.

\textbf{Experimental scale and model selection.} LD3 results come from small samples (20–80 questions) with one training run and one evaluation, and on 80 questions about $\pm$3 questions is noise; the final weights were selected from several variants on the evaluation sets. Intervals need to be given on more questions and over repeated training runs, and comparisons with similar methods (retrieval augmentation, methods with precomputed KV, conventional dense retrievers) need to be added.

\textbf{Measurements not yet done.} The following are marked ``not measured'' in the text: the GSM8K 400 questions for the final weights and the no-tools baseline; the tampered-page test and general-ability probe for the final weights; held-out question answering for page-reading SFT and earlier weights; the end-to-end latency comparison with ``tool call plus client round trip''; the comparison with a conventional dense retriever; and the Qwen3.5-9B private handbook and tool table score with the tb push question removed (its per-question outputs must be fetched from the training machine).

\textbf{The other side of relying on sources.} The model relies on the sources, and when they are wrong it uses them anyway: after page-reading SFT, when the numbers on calculator pages are altered, the model writes the altered number in 39 of 60 cases. Preference training changes this: when the page conflicts with its own result, the branch trained only on calculation-problem pairs tends to trust itself, and copying of the tampered value drops to 14/60; the final weights have not been tested. Sources should be labeled with provenance and trust level, and conflicting sources are not yet handled.

\textbf{Multi-page enumeration.} When one key has several records, several pages must be read at once and the records listed one by one. Source text in context gives recall 0.79; with training on single-page readout only, recall is 0.08, and with enumeration training added 0.40; the gap is on questions with many candidates, and training needs more pages.

\textbf{Copying the wrong line on dense pages.} Most errors in held-out question answering occur when the page has 2–3 lines with different items for the same date: the model copies another line, or even merges two lines into one that is not on the page; this needs an SFT stage that supervises only line-by-line copying, as was done for reading numbers.

\textbf{Gated DeltaNet layers cannot see pages.} Pages are mounted only on full-attention layers, so three-quarters of LD3's layers cannot see them; long-range information has to reach the recurrent state through the attention outputs. Injecting the page's final recurrent state as the initial state gives no gain on 60 memo questions (35 lookup, 10 counting, 6 comparison, 9 earliest-date): 55/60 versus 55/60. That page position does not matter has only been tested on short pages, with 3 pages or fewer.

\textbf{Cost of in-place execution.} Search and the calculator run synchronously within the generation loop, so while they run, decoding of the other requests in the same batch is blocked; search averages 1.24 ms, but its 99th percentile is 8.35 ms, and larger document stores or slower tools will require asynchronous execution. Token-for-token identity between speculative and ordinary decoding has been verified only under greedy decoding.

\textbf{Task coverage.} Only single-hop retrieval, short answers and arithmetic were tested; code (which requires copying identifiers verbatim), multi-hop retrieval and long answers have not been evaluated systematically; the document overlap of the held-out set is described in Section 6.1.

\textbf{Limits of transfer without training.} The DS4 results come from one greedy evaluation without training; for search pages mounted mid-thinking, real mounting scores 6–16 questions below prefix replay depending on how pages are encoded, with many pages separate encoding loses more (9/30 with 32 pages), so pages must be encoded together and per-page reuse is lost; the remaining 6 questions are tied to the thinking already written not seeing the page (with pages encoded together, full recomputation after mounting returns to 53), and whether page-reading training or partial recomputation closes this gap has not been tested. On DS4 a page's KV is as large as that of an ordinary token outside the window, so pages save dialogue sequence length and repeated prefill, not KV storage.

\textbf{Service integration.} The LoRA trained in this paper has not yet been loaded and evaluated on the server implementation; the skipping rules of line-based recognition exist only on the server and have not been evaluated; the effect of source updates holds only by design and has had no dedicated experiment; integration into general inference engines such as SGLang has not been done either, and real mounting on DS4 exists only in the reference inference code.

\section{Conclusion}
zmem lets the inference server supply deterministic sources during generation at the model's request: the model writes an instruction on a line of its own in its thinking, the server recognizes it by line, executes it in place and writes the result as a page, which the generator itself encodes and which is mounted on all full-attention layers; the sources go through attention, not through the context. The document service uses an inverted literal index and a content-keyed page cache; a search costs much less than one decoding step, and on a page cache hit mounting a page needs only an upload and a rotation. The experiments show that, for knowledge the model does not have, generation can thereby rely on the sources rather than on memory in the parameters: on private sources, correct answers rise from 3/16 and 0/12 to 15/16 and 9/12, on par with source text in context; when the model issues search instructions itself, it answers 44/48 held-out questions on synthetic memos and 11/13 on the private handbook and tool table; on arithmetic, a controlled test, the model copies results verbatim from the page with no loss in score. In our setting this depends on two things: the page being encoded by the generator itself and mounted on all full-attention layers, and the two training stages, in which page-reading SFT teaches the ability and on-policy preference training forms the habit. Such knowledge therefore need not be trained into the model: the model only needs to know what to look up and how to use what it finds, and whether the answer is right depends mainly on the sources and on block selection. On DeepSeek-V4-Flash, whose attention combines a sliding window with compressed KV, the model reads pre-mounted pages and calculator pages mounted mid-thinking without any training; for search pages mounted mid-thinking, the pages must be encoded together and the thinking already written must have seen them to reach the prefix-replay upper bound; with many pages encoded together, 32 mounted pages still match source text in context.

\section*{Acknowledgments}
Liwei Zhang would like to thank his family: his mother, for raising him; his wife, for making it possible for him to focus on this work; and his daughter and son, for the endless joy they bring. If you find this work useful, please let me know: I would love to tell my mother about it. It would make her day.

\clearpage
\bibliographystyle{plainnat}
\bibliography{references}
\clearpage
}{}

\phantomsection\label{sec:zh}
\setcounter{section}{0}
\setcounter{table}{0}
\setcounter{figure}{0}
\setcounter{footnote}{0}
\renewcommand{\thesection}{\arabic{section}}
\renewcommand{\thetable}{\arabic{table}}
\renewcommand{\thefigure}{\arabic{figure}}
\renewcommand{\figurename}{图}
\renewcommand{\tablename}{表}
\renewcommand{\abstractname}{摘要}
\renewcommand{\refname}{参考文献}
\renewcommand{\appendixname}{附录}
\begin{center}
{\LARGE\bfseries \paperTitleZh\par}
\vspace{0.8em}
{\large \paperAuthorZh\par}
\vspace{0.4em}
2026 年 12 月
\end{center}
\begin{abstract}
生成模型的知识存在参数里:训练之后才出现的新知识、只存在于组织内部的隐知识,它无从知道,却常常照样自信地编造。现有做法要么把这些知识训进模型,周期长且知识一变就要重训;要么把资料作为文本放进上下文,上下文随资料增长。本文提出 zmem,让推理服务端在生成过程中按模型的请求补充确定性资料:模型在思考中单独写一行检索指令(隐工具),服务端就地执行,把命中的资料写成一“页”,由生成模型自己编码成 K/V,挂到全部全注意力层上(隐上下文);页对之后生成的 token 可见,但不进入序列、不出现在对话文本里,生成也不中断。服务端的资料库用倒排字面索引,312 MB 资料上单次检索平均 1.2 ms,文档增删即时生效;页按内容缓存,可跨请求复用。我们在字节级混合注意力模型 LD3 和 Qwen3.5-9B 上实现并评测了 zmem,得到四条结论。第一,对模型不掌握的知识,生成可以依赖确定性资料,而不必把知识训进模型:在私有工具表和工程手册上,不给资料时答对 3/16 和 0/12,错的全是编造,挂上资料页后答对 15/16 和 9/12,与把原文放进上下文相当,提示短 10–14 倍;模型在思考中自己发检索指令时,留出问答中合成备忘录答对 44/48,私有手册与工具表答对 11/13。第二,页由生成模型自己编码、挂满全部全注意力层时,零训练即可读出一部分内容,加一个小 LoRA 后全部读出;我们的对照不足以单独确定编码方的作用。第三,预挂页、不开思考时,文字页零训练即可读;思考中途挂上的页和页上的数字,模型要经过训练才会采信和逐字复制,“有资料就用资料”的习惯靠 on-policy 偏好训练养成;在算术这一受控测试上,训练后模型读页 193/194 正确,成绩与不用工具时持平;Qwen3.5-9B 上同一训练框架把合成备忘录留出问答从 0/48 提到 42/48。第四,页不占上下文:8 轮资料问答中每轮预填充从 2.7–2.9 s 降到 0.49 s,首次访问资料时编码页的代价与预填充原文相近,收益来自复用;在服务端实现上,页缓存命中时首 token 延迟从 2.0 s 降到 0.23 s。此外,在滑窗加压缩 KV 结构的 DeepSeek-V4-Flash 上,模型不经训练就能用页:预挂页时与原文进上下文持平,写进对话序列的 token 少 13–19 倍;把页真正写进 KV、在思考中途挂上时,计算器页不受影响,检索页的留出问答从前缀重放的 53/61 降到 37/61,改进页的编码后为 47/61,余下的差距与已写的思考看不到页有关;页多时要把页连起来编码,挂 32 页时单独编码答对 9/30,连起来编码 30/30。

\end{abstract}
\IfFileExists{en.tex}{%
\noindent\small 本文为同一篇论文的中文版;英文版在前(第 1 页起)。两版设计与数字完全一致,参考文献见英文版末。
\normalsize}{%
\noindent\small 【试排稿】仅中文部分;英文版在中文稿定稿后翻译,届时英文在前、中文在后。
\normalsize}
\section{引言}
生成模型知道的东西存在参数里。这种知识是概率性的:模型对见得多的事实答得准,对见得少的事实答得含糊。有两类知识它无从知道:一类是\textbf{新知识},在训练之后才出现,比如上周才改的接口;另一类是\textbf{隐知识},从不公开,只存在于组织内部,比如一个团队内部的命令行工具、一份私有手册。面对这两类问题,模型常常照样给出流畅而错误的回答。

要让模型用上它不知道的知识,现有做法有两条路。一条是训进参数:继续预训练或微调。这条路周期长,知识一变就要重训,而且用微调灌进新知识会让模型更容易编造 \citep{gekhman2024finetuning}。另一条是放进上下文:检索增强 \citep{lewis2020rag} 把资料片段作为文本拼进提示,工具调用 \citep{schick2023toolformer} 把工具的返回作为一轮消息写回对话。这条路不用重训,但资料占用序列位置:资料越多、对话越长,预填充越慢,KV 缓存越大;工具调用通常还要停下生成、回到客户端执行、再带着结果重新请求。

本文的出发点是:推理服务端是补充资料的好位置。服务端控制着生成,能在模型需要资料的那一刻就地执行查询或计算,不必停下生成;服务端也控制着注意力的输入,资料可以不作为文本进入序列,而直接作为 K/V 交给注意力层。本文的前两个生成模型都是\textbf{混合注意力}结构:一部分层是对全部历史做注意力的\textbf{全注意力层},其余是 Gated DeltaNet \citep{yang2025gdn} 这类带门控的线性递归层。第 6.9 节另在滑窗加压缩 KV 结构的 DeepSeek-V4-Flash 上不经训练检验 zmem。我们把这一机制称为 \textbf{zmem},它由两部分组成:

\begin{itemize}
\item \textbf{隐工具}:生成模型在思考中单独写一行指令,例如 \texttt{\#!检索: tb push}(查一个内部命令行工具的用法)。这一行写完(遇到换行)的那一刻,服务端执行它;模型不接收任何返回 token。
\item \textbf{隐上下文}:服务端把执行结果写成一段定长文本,称为\textbf{页},由生成模型自己做一次短的前向,截取各全注意力层的 K/V,挂在序列 K/V 之前。之后生成的每个 token 都看得见页,但页不在序列里,也不出现在对话文本里。模型把页上需要的那一行复制进思考,接着推理。
\end{itemize}
这里的\textbf{确定性资料}指内容固定、可以核对的资料:文档原文、数据库记录、程序算出的结果,区别于参数里概率性的记忆。zmem 带来的收益里,最重要的是第一条:对模型不掌握的知识,\textbf{生成可以依赖确定性资料}。模型不必记得答案,只需要知道去查什么、怎么用查到的东西;答案是否准确,主要取决于资料本身和选块是否命中。由此,这类知识不必再训进模型,资料库更新后,下一次检索就用上新资料。其余收益都由“资料走注意力、不走上下文”派生:上下文不随资料增长;页与位置无关,可以跨请求复用;一次生成内完成查询,不需要客户端往返;生成模型的参数不动,只加一个小的低秩适配器(LoRA \citep{hu2021lora})。zmem 与我们的质量检查器 \citep{zhang2026qc} 同属一类做法:推理服务端在生成过程中读取模型的输出并据此行动;质量检查器检查和纠正输出,zmem 按模型的请求补充资料。

把资料挂到注意力上并不天然成立。本文回答三个问题:页怎样编码、挂在哪里,模型才读得出来;服务端怎样识别指令、执行查询、管理页,才能不打断生成且足够快;模型怎样学会读页,并在有资料时真的用资料。对应地,zmem 的设计有四个要点:

\begin{enumerate}
\item \textbf{页由生成模型自己编码,挂满全部全注意力层}(第 3.3 节)。
\item \textbf{按行触发,就地执行}(第 3.2、3.6 节)。指令必须单独成行、以换行结束才触发,工具调用段和代码块里的行不触发;服务端在生成循环内执行,投机解码 \citep{leviathan2023speculative} 下截到指令行再挂页。
\item \textbf{高速的资料服务}(第 3.4、3.5 节)。资料库用倒排字面索引,文档增删即时生效;页在规范位置编码、按内容缓存,挂载时再旋转到目标位置,沿用位置无关缓存的做法 \citep{hu2024epic,li2026inferscale}。
\item \textbf{两段训练让模型用上资料}(第 4 节)。读页 SFT(监督微调,supervised fine-tuning)教会读页的能力;on-policy 偏好训练(训练数据由被训练的模型自己采样)养成用资料的习惯。
\end{enumerate}
实验得到五条主要结论:

\begin{enumerate}
\item \textbf{对模型不掌握的知识,生成可以依赖确定性资料,不必把知识训进模型}(第 6.2 节)。在私有工具表和工程手册上,不给资料时答对 3/16 和 0/12,错的全是编造;按问题预挂资料页后答对 15/16 和 9/12,与把原文放进上下文相当,提示短 10–14 倍。模型在思考中自己发检索指令时,留出问答中合成备忘录答对 44/48,私有手册与工具表答对 11/13。
\item \textbf{页由生成模型自己编码、挂满全部全注意力层时,零训练即可读出一部分}(第 6.4 节)。挂满 16 层时零训练读出 12/40,加一个小 LoRA 后 40/40;外来编码器挂两层、生成模型自己编码挂两层,都读出 0/40。外来编码器只在两层上测过,这组对照不足以单独确定编码方的作用。
\item \textbf{预挂页、不开思考时,文字页零训练即可读;思考中途的页和页上的数字要训练才会被采信、被逐字复制,用资料的习惯靠 on-policy 偏好训练}(第 6.2、6.3、6.5、6.6 节)。零训练时模型读私有工具表答对 14/16;挂着只在备忘录页上训练过的读页 LoRA 时,模型在思考中仍不读计算器页上的数字;在算术这一受控测试上,两段训练后读页 193/194 正确,成绩与不用工具时持平(78/80)。Qwen3.5-9B 上同一训练框架把合成备忘录留出问答从 0/48 提到 42/48。
\item \textbf{页不占上下文,资料服务够快}(第 6.7 节)。在 MLX 实现上,8 轮资料问答中每轮预填充从 2.7–2.9 s 降到 0.49 s;首次访问资料时编码页的代价与预填充原文相近,8 轮的预填充与冷编码合计 20.2 s,原文进上下文为 22.3 s。在服务端实现上,页缓存命中时首 token 延迟从 2.0 s 降到 0.23 s。服务端资料库在 312 MB 资料上单次检索平均 1.2 ms。
\item \textbf{更强的模型不经训练即可用页;真挂载时,思考中途挂上的检索页还有差距}(第 6.9 节)。DeepSeek-V4-Flash 不挂任何 LoRA,预挂页时与原文进上下文持平,挂 32 页时对话序列仍是 67 token;把页真正写进 KV 后,思考中途挂上的计算器页读对 91/92,检索页的留出问答为 37/61(前缀重放 53/61),改进页的编码后为 47/61;页多时要连起来编码(挂 32 页时 9/30 对 30/30)。
\end{enumerate}
本文其余部分安排如下。第 2 节回顾相关工作。第 3 节给出 zmem 的设计:总览、指令协议、页的编码与挂载、页缓存、资料服务、就地执行与协议护栏。第 4 节讲怎样训练生成模型读页、用页。第 5 节介绍四套实现。第 6 节是评测:先看生成能否依赖资料,再用算术做读页的受控测试,然后看挂载方式与训练各阶段的作用、在另一个模型上的复现,然后是开销与检索方式,最后检验更大的模型能否不经训练使用 zmem。第 7、8 节是局限与结论。全文用一个贯穿的例子:用户问团队内部的 \texttt{tb} 命令行工具怎样一次推送一批数据点,这是模型不可能从公开语料里学到的隐知识;模型在思考中写出 \texttt{\#!检索: tb push},服务端命中工具表里 \texttt{tb push} 的那一块,写成一页挂上;模型把页上 \texttt{--points} 一行复制进思考,再据此作答。第 6.2 节给出这一问的实测结果。

\section{背景与相关工作}
zmem 涉及四条工作线:生成中的工具调用与检索、把外部知识作为 K/V 交给注意力、预计算 KV 的复用、以及新知识训进参数的代价。本节逐条说明 zmem 与它们的关系;单看每一个组成部分都有先例,本节末尾说明 zmem 的不同在于组合与位置。

\textbf{生成中的工具调用与检索。} Toolformer 让模型在文本中自己插入计算器、搜索等 API 调用 \citep{schick2023toolformer};TALM \citep{parisi2022talm} 与 ToolkenGPT \citep{hao2023toolkengpt} 也让模型在生成中调用工具,后者把工具表示为可学习的特殊 token;ReAct 让推理与行动交替 \citep{yao2022react},PAL 把计算交给解释器执行 \citep{gao2022pal}。在推理模型上,Search-o1 让模型在思考中途自主发出搜索查询 \citep{li2025searcho1},Search-R1 用强化学习训练多轮检索 \citep{jin2025searchr1},ReaLM-Retrieve 学习何时检索 \citep{guo2026when}。检索增强一侧,RAG \citep{lewis2020rag} 与 REPLUG \citep{shi2023replug} 把检索段落作为生成条件,Self-RAG 由模型决定何时检索 \citep{asai2023selfrag},FLARE 在低置信时主动检索并重写 \citep{jiang2023flare}。这些工作的结果都以 token 回到序列:要么写进上下文,要么插回推理链。系统侧,InferCept 让推理服务在工具调用期间保留 KV、避免整段重算 \citep{abhyankar2024infercept},Conveyor 在解码中提前执行工具调用 \citep{xu2024conveyor},但工具结果仍作为新 token 追加。zmem 继承了“模型在生成中写一行指令”的做法,不同在于指令在服务端内就地执行,结果不进入序列。

\textbf{把外部知识作为 K/V 交给注意力。} 与 zmem 最接近的是 Memory³ \citep{yang2024memory3}:它把知识库离线编码成同一模型的稀疏 K/V,解码时每生成 64 个 token 就做一次向量检索,换上新的记忆继续生成,记忆不进入 token 序列。zmem 与它的区别在于:检索由模型在思考中显式写指令触发,而不是按固定间隔自动进行;除检索外还有计算器这类确定性工具;挂的是全部全注意力层的完整 K/V;不需要从头预训练,只在现成模型上训一个小 LoRA。KBLaM 用外部句子编码器把知识三元组编成 K/V,在请求开始时整体挂上 \citep{wang2024kblam};Knowledge Packs 用同一模型预算知识文本的 KV 并注入,不需要训练 \citep{pustovit2026knowledgepacks};Knowledge Capsules \citep{ju2026capsules} 与 InferScale \citep{li2026inferscale} 也在生成前注入预算的 K/V。这些方法都在请求开始前由外部决定注入什么,而 zmem 在生成中途按模型的请求挂载。另一类方法用独立的编码器或额外的注意力通道接入外部信息:RETRO 用交叉注意力每 64 个 token 检索一次 \citep{borgeaud2021retro},CEPE 用小编码器并行编码长输入 \citep{yen2024cepe},xRAG 把文档压成一个嵌入 token \citep{cheng2024xrag},TokenMem 为冻结模型另开一条知识通道 \citep{yu2026tokenmem};这些方法为外部编码器或新通道做了专门训练。zmem 不加新通道,页由生成模型自己编码,走原有的自注意力;在我们的设置下,一个只训了少量步数的外来小编码器造出的 K/V 读不出内容(第 6.4 节)。Memorizing Transformers \citep{wu2022memorizing}、LongMem \citep{wang2023longmem}、Focused Transformer \citep{tworkowski2023focused} 和 Unlimiformer \citep{bertsch2023unlimiformer} 检索的是模型自己读过的上下文,目的是延长上下文,而不是引入外部的确定性资料。

\textbf{预计算 KV 的复用与位置无关缓存。} Prompt Cache \citep{gim2023promptcache}、RAGCache \citep{jin2024ragcache} 与 CAG \citep{chan2024cag} 复用预先算好的上下文 KV;Block-Attention \citep{ma2024blockattention}、TurboRAG \citep{lu2024turborag}、KVLink \citep{yang2025kvlink} 让检索块独立编码、重排位置,并微调模型适应;APE \citep{yang2025ape}、CacheBlend \citep{yao2024cacheblend} 与 CacheFocus \citep{lee2025cachefocus} 不训练或只做少量重算。EPIC \citep{hu2024epic}、MEPIC \citep{wang2025mepic}、LazyAttention \citep{xia2026lazyattention} 和 InferScale \citep{li2026inferscale} 存放未施加旋转位置编码(RoPE \citep{su2021roformer})的 key、在挂载时再施加位置,使同一份 KV 可以复用于任意位置;预编译的 KV 经旋转重定位后也可以拼接到任意上下文 \citep{li2026notes}。zmem 的页缓存(第 3.4 节)采用同样的做法,不作为本文的贡献。这些工作里块仍是提示的一部分,在请求开始时放入;zmem 的页在序列之外,在生成中途挂载。

\textbf{新知识训进参数的代价。} 用微调注入新知识时,模型学得慢,学进去以后更容易产生幻觉 \citep{gekhman2024finetuning};长尾知识上参数记忆不可靠,检索的增益最大 \citep{mallen2022trust}。把文档知识蒸馏进可插拔的 LoRA \citep{caccia2025knowledge,su2025parametric}、为每个语料训练一份 KV \citep{eyuboglu2025cartridges}、扩大参数化记忆 \citep{berges2024memory} 或把新知识注入记忆专家 \citep{xu2026ring},知识都还是要训练进去,资料一变就要重训。zmem 的 LoRA 只学“有资料就用”,与资料内容无关。资料放进上下文也不等于被用上:模型对长上下文中段的信息利用较差 \citep{liu2023lost}。

\textbf{zmem 的不同。} 上述每一个组成部分都有先例:模型在生成中触发工具、同一模型编码的 K/V 不进序列、位置无关的 KV 缓存、推理服务处理生成中途的调用。zmem 的不同在于组合与位置:由模型在思考中显式写一行指令触发;计算器与检索走同一套机制,在推理服务端内就地执行,生成不中断;结果由生成模型自己编码,挂在全部全注意力层上,不进序列;在现成的混合注意力模型上只训小 LoRA,用读页 SFT 与 on-policy 偏好训练让模型真正用上资料。在我们检索到的工作中(截至 2026 年 11 月),没有看到把这几点放在一起的。

\section{设计}
本节回答前两个问题:资料以什么形式、由谁编码、挂在哪里,模型才能在生成中读到它;服务端怎样识别指令、执行查询、管理页,才能不打断生成且足够快。3.1 节是总览,3.2–3.6 节依次讲指令协议、页的编码与挂载、页缓存、资料服务、就地执行与协议护栏。本节只写服务端已实现的内容;评测脚本与服务端的差异在第 5 节和 6.1 节说明。

\subsection{总览}
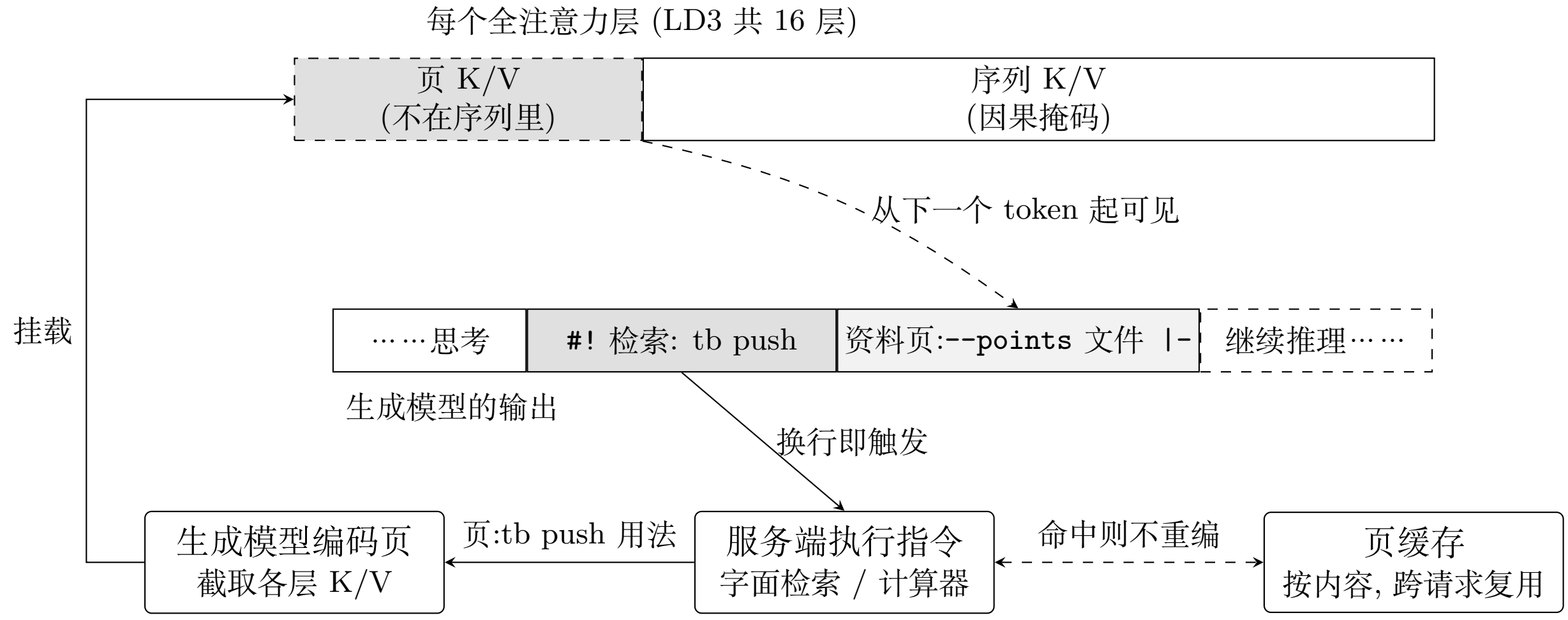
\begin{figure}[htbp]
\centering
\begin{tikzpicture}[font=\small, >=stealth,
  box/.style={draw, rounded corners=2pt, minimum height=0.95cm, align=center, inner sep=4pt},
  tok/.style={draw, minimum height=0.65cm, align=center, inner sep=2pt, font=\footnotesize},
  kv/.style={draw, minimum height=0.75cm, align=center, inner sep=2pt, font=\footnotesize},
  lab/.style={font=\footnotesize, align=center}]
\node[kv, minimum width=3.6cm, fill=black!12, dashed] (pkv) at (1.4,2.5) {页 K/V\\(不在序列里)};
\node[kv, minimum width=8.2cm, right=0pt of pkv] (skv) {序列 K/V\\(因果掩码)};
\node[lab, above=2pt of pkv.north east] {每个全注意力层(LD3 共 16 层)};
\node[tok, minimum width=2.0cm] (t1) at (1.0,0) {…… 思考};
\node[tok, minimum width=3.2cm, right=0pt of t1, fill=black!12] (t2) {{\ttfamily\#!}检索: tb push};
\node[tok, minimum width=3.4cm, right=0pt of t2, fill=black!5] (t3) {资料页:{\ttfamily -{}-points} 文件{\ttfamily |-}};
\node[tok, minimum width=2.4cm, right=0pt of t3, dashed] (t4) {继续推理 ……};
\node[lab, below=2pt of t1.south west, anchor=north west] {生成模型的输出};
\node[box, minimum width=3.1cm] (srv) at (5.3,-2.3) {服务端执行指令\\\footnotesize 字面检索 / 计算器};
\node[box, minimum width=3.1cm] (enc) at (-0.4,-2.3) {生成模型编码页\\\footnotesize 截取各层 K/V};
\node[box, minimum width=3.1cm] (cache) at (11.2,-2.3) {页缓存\\\footnotesize 按内容,跨请求复用};
\draw[->] (t2.south) -- node[right, lab] {换行即触发} (srv.north);
\draw[->] (srv.west) -- node[above, lab] {页:tb push 用法} (enc.east);
\draw[<->, dashed] (srv.east) -- node[above, lab] {命中则不重编} (cache.west);
\draw[->] (enc.west) -- ++(-0.6,0) |- node[pos=0.25, left, lab] {挂载} (pkv.west);
\draw[->, dashed] (pkv.south east) to[bend left=12] node[pos=0.55, right, lab] {从下一个 token 起可见} (t3.north);
\end{tikzpicture}
\caption{zmem 的一次隐工具调用(示意)。模型在思考中写出检索指令,换行时服务端在资料库里检索,把命中的块写成一页;页由生成模型自己编码,K/V 挂在每个全注意力层的序列 K/V 之前。模型下一行把页上相关的一行复制成「资料页:…」,接着作答;页不进入序列,对话文本里也没有检索结果。}
\label{fig:arch}
\end{figure}

图 1 是一次隐工具调用。模型照常在 \texttt{\textless{}think\textgreater{}} 里推理;需要外部信息时,它单独写一行 \texttt{\#!工具名: 参数}。这一行以换行结束时,服务端解析并执行指令,把结果写成一页;页由生成模型自己编码,K/V 挂到全部全注意力层上。从模型生成的下一个 token 起,页就可见。模型把页上需要的内容复制进思考(检索写 \texttt{资料页:…} 一行原文,计算器写 \texttt{= 结果}),然后继续推理。整个过程在一次生成内完成,对话文本里只有模型自己写的指令行和复制行,没有工具结果本身。

本文的两个生成模型都是混合注意力结构:LD3 由 Qwen3.8-27B 字节化而来,一字节一 token \citep{zhang2026onebyte},共 64 层,其中 48 层 Gated DeltaNet、16 层全注意力(每 4 层一层);Qwen3.5-9B 共 32 层,其中 8 层全注意力。页只挂在全注意力层上,Gated DeltaNet 层看不到页(第 7 节讨论)。

\subsection{隐工具:按行触发的指令}
\textbf{格式。} 一条指令是单独的一行:行首为 \texttt{\#!},后接不含空白的工具名、冒号和参数,以换行结束。服务端实现了两个工具:

\begin{itemize}
\item \texttt{\#!检索: 关键词}。关键词是实体或日期加类别词,例如 \texttt{tb push}、\texttt{3 月 5 日 值日},不写整句;\texttt{\#!检索@文档名: 关键词} 把检索限定在一份文档里。这是 zmem 的主要用途。
\item \texttt{\#!计算器: 公式}。公式只含数字、小数点、四则运算和括号,不写等号、单位和百分号。计算本身并不难;本文用它做一个结果可以精确核对的受控测试,检验模型能否从页上逐字复制新的数字(第 6.3 节)。
\end{itemize}
模型在 \texttt{\textless{}think\textgreater{}} 内写指令,训练与示例都如此;指令行是思考的一部分,对用户是否可见,与思考内容的展示方式相同。

\textbf{按行识别。} 服务端在生成流上维护一个行缓冲,每凑满一行(遇到换行)才判断它是否为指令;不在行首的 \texttt{\#!}、没写完的行都不触发。为了不误触发,有两类行一律跳过:工具调用段(\texttt{\textless{}tool\_call\textgreater{}} 与 \texttt{\textless{}/tool\_call\textgreater{}} 之间)里的行,以及代码块(以三个反引号或 \texttt{\textasciitilde{}\textasciitilde{}\textasciitilde{}} 开头的行打开、关闭)里的行。代码里常见的 \texttt{\#!/usr/bin/env python3} 一类脚本首行,或者代码与工具参数里恰好形如指令的行,都不会被执行。新消息开始时两种状态清零。提示本身也按同样的规则过一遍:提示以一条完整指令行结尾时,服务端在预填充之前就执行它,页对整个提示可见,相当于预先挂页;提示以半行指令结尾(如 \texttt{\#!检索: })时,由模型补完关键词后触发。

\textbf{页的内容。} 页的内容格式按工具与结果分四种(表 1)。计算器出错时把分类后的原因写进页(公式为空、含等号、含文字或单位、括号不配对、除零等),让模型据此改写公式。

\begin{table}[htbp]
\centering
\footnotesize
\caption{页的内容格式。}
\label{tab:pagefmt}
\begin{adjustbox}{max width=\textwidth}
\setlength{\tabcolsep}{3.5pt}
\begin{tabular}{lll}
\toprule
工具 & 命中 / 成功 & 未命中 / 出错 \\
\midrule
检索 & 命中的前 3 块原文 & 一页 \texttt{资料里没有找到「关键词」} \\
计算器 & \texttt{\#!计算器: 式子} 换行 \texttt{= 结果} & \texttt{\#!计算器: 式子} 换行 \texttt{错误: 原因} \\
\bottomrule
\end{tabular}
\end{adjustbox}
\end{table}
模型读页后的动作也是协议的一部分:检索页之后先把相关的那一行原文复制成 \texttt{资料页:…},再据此作答;页上没有就答“资料里没有”,不编造;计算器页之后写 \texttt{= 结果} 再继续。

\subsection{隐上下文:页的编码与挂载}
页是定长的一段文本:检索页 1 KB,计算器页 256 字节。页正文外面套一个角色外套,LD3 用 \texttt{\textless{}\textbar{}im\_start\textbar{}\textgreater{}reference} 开头、\texttt{\textless{}\textbar{}im\_end\textbar{}\textgreater{}} 结尾,Qwen3.5-9B 用 \texttt{zmemory} 作角色名;不足定长的部分用换行补齐。

\textbf{编码。} 页由\textbf{生成模型自己}前向编码:无梯度、推理模式,在每个全注意力层截取页的 K 和 V。

\textbf{挂载。} 每个全注意力层计算时,把页的 K/V 拼在序列 K/V 之前;序列部分照常用因果掩码,页对序列中的每个位置都可见。页位置的注意力分数加一个每层可学的标量偏置(\textbf{页偏置},初值 0,训练后接近 0,见 6.1 节)。页挂在\textbf{全部}全注意力层上:同样由生成模型自己编码,挂满 16 层时零训练即可读出一部分内容,只挂两层时没有读出(第 6.4 节)。我们的猜测是,逐字复制依赖多层协作的回路,只给其中两层看页不够。

\textbf{位置。} 多页按出现顺序排在序列之前的负位置上:当前有 k 页、每页长 n 时,第 j 页(从 0 数)占位置 (j$-$k)$\cdot$n 到 (j$-$k+1)$\cdot$n$-$1,最新的页最靠近对话。

\textbf{生命周期。} 一轮内页只增不减,跨轮可以换。页不写入序列缓存:换掉页只是失去“之后的 token 回头重读原文”的能力,模型已经复制进思考的内容留在序列里。

\subsection{页缓存:编码与位置解耦}
按 3.3 节的位置规则,每多一页,之前所有页的位置都要挪动;若页的 K 存的是施加旋转位置编码之后的值,就要全部重编。服务端沿用位置无关缓存的做法 \citep{hu2024epic,li2026inferscale}:页在\textbf{规范位置} 0 到 n$-$1 上编码,截取旋转位置编码\textbf{之前}的 K 和 V 存入页缓存;挂载时再按目标位置旋转 K。页内注意力只依赖相对位置,Gated DeltaNet 层没有位置,所以这样做与直接在目标位置编码在数学上等价。我们在一个小型随机权重模型上用单精度 CPU 参考实现做了对拍:规范位置编码再旋转,与直接在负位置编码相比,对数概率差为 0.00000,贪心输出 8/8 相同。

于是页缓存的键只剩页的内容。页缓存在主机内存里,按最久未用淘汰;同一份资料编码一次,换布局、换请求都直接复用,命中时只需上传并旋转,1 KB 页约 3 ms。两个请求把同一页挂在不同位置时,两次都命中缓存。

\subsection{资料服务}
推理服务端同时管理资料库。设计目标是让一次检索的代价远小于一步解码,从而可以在生成循环内同步执行。

\textbf{存储与切块。} 文档存在 SQLite 里,按行切成不超过 1 KB 的块;超长的行在 UTF-8 字符边界处硬切。

\textbf{倒排字面索引。} 内存里只放每块的小写文本和一张倒排表(词 $\rightarrow$ 含该词的块号)。分词时 ASCII 词按整词切出、转小写,中文取单字和相邻二字。检索时只给倒排表里出现过查询词的块打分,分数是命中词的 IDF 之和;同时含全部查询词、并且整个关键词连续出现的块分数加倍;取前 3 块各写成一页,原文按块号回 SQLite 取。

\textbf{热更新与可见范围。} 新文档的块增量加入索引,删除或覆盖文档时从 SQLite 整体重建索引,都不需要重启服务。请求可以指定本次可见的文档集合,检索只在其中进行;\texttt{\#!检索@文档名:} 进一步限定到一份文档。资料留在服务端,按请求挂载,不进入模型参数。

\textbf{预挂页。} 除了模型自己发指令,客户端也可以在请求里直接给出要挂的页(每页带标签),或者让提示以一条完整的检索指令结尾(3.2 节),服务端在预填充前挂好。

\textbf{速度。} 在 LongBench v1 \citep{bai2024longbench} 全部上下文组成的 312 MB 资料(34.9 万块)上,单线程检索 406 个查询:平均 1.24 ms,中位数 0.48 ms,99 分位 8.35 ms;建库 7.6 s,进程常驻内存 0.86 GB(Apple M5 Pro)。逐块扫描的做法在同一资料上平均 311 ms、建库 141 s、常驻内存 6.7 GB;在 17 MB 子集上两者的前 3 块对 406 个查询中 402 个完全相同,差异全部来自整句命中改为按整词判断。

\textbf{评测所用的检索。} 第 6 节评测所用的检索与服务端相近,但不完全相同;连同服务端共有四套,各表注明所用的一套:(1)服务端检索,即本节所述;(2)评测检索器,用于留出问答和偏好训练采样,两个生成模型共用:词项是英文词、日期和两字以上的中文串,按整词边界匹配,日期与英文词的 IDF 加倍,出现在半数以上块里的词不计分,另有类别词同义归一(如“出差、出行、行程”归为“去”)、整个关键词命中加分、日期与类别词同在一行加分,取前 3 块;(3)按问题预挂,用于表 2:问题里的英文标识符与中文二字按子串匹配、IDF 加权,在字面候选内用生成模型第 31 层隐状态重排,取 4 块;(4)零训练块打分对照,用于表 9,其中字面分是主键串在块中的出现次数。

\subsection{就地执行与协议护栏}
\textbf{就地执行。} 指令在生成循环内同步执行:检索走 3.5 节的资料服务;计算器按优先级和括号求值,不合规的公式返回分类后的错误原因。执行完成后页立即挂上,下一步前向就带页。开启投机解码时,服务端在每步被接受的 token 里逐个判断,命中指令行就截到该换行、丢掉之后的草稿(它们没看见页),挂页后再继续;贪心解码下,这样的输出与不开投机解码逐 token 相同。

\textbf{协议护栏。} 服务端在解码期可加两条协议级的 logits 掩码,按请求开启。第一,思考开头的前 N 字节不许出特殊 token(N 按请求设定,评测所用的取值见 6.1 节),迫使模型先写出公式或关键词,防止思考刚开始就关闭。第二,上一行以 \texttt{= } 开头(即刚复制完计算结果)时,新一行行首不许再出 \texttt{=},拦住 \texttt{= N} 式的无限重复。训练时计算对数概率也加同样的掩码(第 4.4 节)。

\section{训练:让生成模型用上资料}
第 3 节保证了页“读得到”,本节回答第三个问题:模型怎样学会读页,并在有资料时真的用资料。我们把能力和习惯分开:读页、逐字复制是机械能力,用合成数据做 SFT 就能教会;“有资料就用资料”是习惯,要用模型自己的采样做 on-policy 偏好训练。两段都只训 LoRA,生成模型的参数不动。

\subsection{未经读页训练时的能力与缺口}
不挂任何 LoRA(零训练)、预挂页且不开思考时,文字页已经可读:私有工具表 16 题答对 14 题,工程手册 12 题答对 9 题,与备忘录读页 LoRA 相差 0–1 题(第 6.2 节)。缺口有三处。第一,思考中途挂上的页:零训练的模型在思考中自己发检索指令、页中途挂上时,只给短问答示例就不采信页(第 6.2 节的代码示例);挂着备忘录读页 LoRA(只在不开思考的备忘录页上训练过,见 6.1 节)时,模型在思考中也根本不读计算器页——不挂页与挂页写出的数逐条相同,把页上的数改错后,写出篡改值的是 0/60。第二,非自然文本:随机字节零训练只能读出约三成字符。第三,行为:零训练的模型不知道资料已经“看得见”,自由生成时会说“我需要先读取数据”。

让模型在思考中发指令还需要三条提示规则:示例必须是真实的多轮对话(示例轮带 \texttt{\textless{}think\textgreater{}}),写在 system 里的文字示例会让模型把指令写到思考之外;思考开头预填一小段,计算器任务预填 \texttt{Given:},让模型先列已知量,检索任务预填检索指令前缀 \texttt{\#!检索: },模型补写关键词并据页作答;不能用屏蔽 \texttt{\textless{}/think\textgreater{}} 的办法强迫模型继续思考,那会让次优的特殊 token 冒出来,输出乱码。

\subsection{第一段:读页 SFT}
读页 SFT 不是从零开始的。LD3 的 LoRA 依次经过四步:合成备忘录读页(150 步)、备忘录多页枚举(200 步,第 7 节)、计算器页上的读页 SFT(150 步,本节)、三轮偏好训练(第 4.3 节)。前两步只用不开思考的合成备忘录页,得到的权重称为备忘录读页 LoRA(6.1 节)。

本节的数据是合成的。我们用算术题做读页 SFT 的数据,因为结果是模型心算不出、只能从页上复制的多位数,复制得对不对可以精确判定:8 类英文算术小题模板,含多位数乘除,每条 1–3 次计算器调用,页实时生成。两条做法决定了这一段的成败(第 6.5 节):

\begin{itemize}
\item \textbf{页的可见时机与推理一致。} 推理时第 j 页只在第 j 条指令行之后可见;训练时按指令行把轨迹切成段,分段前向,第 j 页只对第 j 条指令之后的 token 可见。若训练时页从段开头就可见,指令行本身已经“看过”页,首步损失只有 0.017,模型学不到读页;改为分段后首步损失为 0.41。
\item \textbf{只监督复制出的字节。} 在合成模板上,只监督 \texttt{= N} 行里的数字,其余 token 权重为 0。监督整段,或给其余 token 0.2 的权重,都会把模板和示例的公式形状带进真题。
\end{itemize}
LoRA 秩 8,挂在 16 个全注意力层的 q、o 投影上,与页偏置一起训练;学习率 2e-5,150 步,从备忘录读页 LoRA 出发。学习率必须低:在读出探针(在 64 块数据里找出一条 \texttt{KEY:} 记录,6.1 节)上,学习率 3e-4 训练 50 步后,零训练已有的读出能力就丧失了(teacher forcing 下的交叉熵从 0.43 升到 4.5;teacher forcing 指以真实前缀为输入逐位计算损失),学习率 2e-5 时 20 步交叉熵已降到 0.17。

\subsection{第二段:on-policy 偏好训练}
读页 SFT 之后,模型会读页,但未必在该用的时候用:有时不问工具直接心算,有时照搬示例的公式形状,有时复制完结果又重复输出。这些是习惯。第二段用 DPO \citep{rafailov2023dpo} 做偏好训练,训练对子取自模型自己的采样:每对包含一条好的轨迹(chosen)和一条差的轨迹(rejected),DPO 提高前者相对后者的概率。

\begin{itemize}
\item \textbf{采样。} 训练集真题,每题采 4 条;第一轮计算题采样温度 0.7,之后各轮温度 1.0、top-p 0.95、top-k 20。服务端实时执行指令、挂页。计算题来自 GSM8K \citep{cobbe2021gsm8k} 训练集,文字题来自备忘录检索、手册和工具表。
\item \textbf{配对。} chosen 是净样本:答对、问过工具、每次都正确读页、没有心算、没有照搬示例、正常结束。rejected 按优先级取:无视页、不问工具、照搬示例、写到长度上限、心算答错、答错;文字题是命中却编造、命中却说没有、写到上限、其他错误。每题最多 2 对。
\item \textbf{损失。} DPO($\beta$ = 0.1)加 0.1 倍的 chosen 负对数似然;参考模型是训练起点。轨迹按采样时的真实过程重放:提示无梯度预填一次,之后分段前向,第 j 页只对第 j 条指令之后可见。
\item \textbf{迭代。} 每轮从当前权重出发,只用当前权重自己采的新对子,训练约 1.6 遍。LD3 的最终权重在读页 SFT 之后迭代三轮,三轮分别 76、78、121 对,共 275 对;例外是第一轮 76 对中的 22 对文字题对子,由计算题偏好训练那一支的权重采样,不符合规则 2(第 4.4 节),之后各轮都由起点自己采样。
\end{itemize}
\subsection{训练中的规则}
以下规则来自对照实验(第 6.5 节),各条后面给出依据;括号里是留出问答(61 题)的成绩:

\begin{enumerate}
\item \textbf{训练与采样逐 token 一致}:页的可见切点、页数与位置、护栏掩码都与采样器相同。这条保证训练目标与推理一致;在我们的对照里,一次加入三项一致性修正后 GSM8K 从 79 题变为 76 题(留出 47/61 变为 51/61),都在噪声内。
\item \textbf{对子 on-policy}:对子由训练起点模型自己采样。我们观察到,从读页 SFT 权重出发、混入另一权重采的对子训练时,GSM8K 为 67 题(46/61),而用同一批新对子从采样它们的权重出发训练时为 78 题(45/61);两者的起点、对子数和步数也不同,这一结论是观察性的。
\item \textbf{不截断循环的 rejected}:把写到上限的循环轨迹截到第一次重复处,被压下去的是正常发指令的前缀,模型学成“发完指令不收尾”,GSM8K 为 48 题(53/61);整段保留时为 76 题(51/61)。
\item \textbf{chosen 的工具次数不少于 rejected}:否则对子之间的差别落在“少调工具”上,模型学成少调工具、合并大公式,GSM8K 为 69 题(52/61);剔除这类对子后为 78 题(53/61)。
\item \textbf{有资料不心算}:这里的\textbf{心算式子}指思考中由模型自己写出结果、未经工具的算式;计数器偏严,会把复述工具结果的式子也算进去。这条规则把答对但思考里有心算式子的样本也作 rejected。在 LD3 上,与同起点、同一批样本但不用这条规则配对的权重相比,心算式子从 22 个降到 1 个,GSM8K 都是 78 题(留出 49/61 对 55/61;两者的对子数也不同,26 对 121);在 Qwen3.5-9B 上,这类对子占六成时 GSM8K 从 76 题降到 63 题,去掉后为 77 题。
\item \textbf{不在 DPO 过的权重上对同一批对子再做 DPO}:那样训练损失与间隔都很好,行为却崩溃(工具调用后陷入循环)。DPO 的损失与间隔只衡量对子的区分度,判断好坏要看留出评测。
\end{enumerate}
\section{实现}
zmem 有四套实现,前三套分别用于训练、大样本评测和在线服务,第四套用于在 DeepSeek-V4-Flash 上检验挂载语义。

\begin{itemize}
\item \textbf{MLX 实现}(Apple M5 Pro,48 GB 统一内存):页编码、挂载、读页 SFT 与 DPO 训练器、采样与评测,8 位量化的 LD3。读页 SFT 用提示前缀缓存后 14 s/步、32 GB。
\item \textbf{PyTorch 实现}(单卡 RTX 6000 Ada,48 GB):推理、采样与 DPO 训练器,与 MLX 共用同一套 8 位权重(逐位相同)。加载同一 LoRA 时,GSM8K 80 题 78 对 79,其中 58 题输出逐字节相同;同配方训练后两边都是 76 题,两边 LoRA 增量的方向余弦为 0.75,只在行为上等价。Qwen3.5-9B 的全部实验在这套实现上。
\item \textbf{服务端实现}:我们自研的 Rust 推理服务实现了 3.2 节的按行触发、3.4 节的页缓存、3.5 节的资料服务与 3.6 节的就地执行和护栏,用 int4 权重。带页的严格对拍在小型随机权重模型上进行:CUDA 实现与单精度 CPU 参考的对数概率差均值 0.004、最大 0.025,与此前带页对拍同量级。服务端用零训练权重验证了页通路:提示前预先挂上手册页时,模型逐字复制出页里的真实参数。
\item \textbf{DS4 实现}(4$\times$H200,用于 6.9 节):前缀重放的客户端直接调用 SGLang 的 token 级生成接口;真挂载是 DeepSeek 发布的参考推理代码 \citep{deepseek2026v4flash} 上的一个约 300 行的补丁,改动压缩器、索引器和注意力三处前向,使预填充可以从任意 128 对齐的位置开始、页单独编码后写进槽位、未挂页的槽位被屏蔽,外加一个按会话持有 KV 缓存的小服务。专家权重由 FP4 无损转为 FP8,因为参考代码的 FP4 矩阵乘在 H200 上处理单个 token 时每次约 400 µs。参考代码逐算子执行,解码约 0.18 s/token,只用于检验挂载语义,不代表服务性能。
\end{itemize}
第 6 节的评测除以下三项外都在前两套实现上进行:6.2 节的代码示例和 6.7 节的页缓存实测在服务端实现上用零训练的 int4 权重,6.7 节的检索速度来自服务端资料库的基准程序。本文训练的 LoRA 在服务端实现上的加载与评测还没做(第 7 节)。评测脚本的指令识别也与服务端不同:它在每个换行处检查最近的文本是否以一条指令结尾,不要求指令在行首,也不跳过工具调用段和代码块;因此 3.2 节按行识别的跳过规则未经评测。

\section{评测}
本节为引言的五条结论提供证据。6.1 节是设置;6.2 节对应结论 1,检验生成能否依赖确定性资料,即本文的主要结论;6.3 节用算术做读页的受控测试,与 6.5、6.6 节一起对应结论 3;6.4 节对应结论 2;6.7 节对应结论 4;6.8 节说明检索方式的选择;6.9 节对应结论 5。

\subsection{设置}
\textbf{模型与权重。} 主实验的生成模型是 LD3,MLX 与 PyTorch 实现都用 8 位量化权重,服务端实现用 int4 权重。\textbf{零训练}只指不挂任何 LoRA。LD3 的 LoRA 训练谱系是:合成备忘录读页(150 步)$\rightarrow$ 备忘录多页枚举(200 步)$\rightarrow$ 读页 SFT(计算器页,150 步)$\rightarrow$ 三轮偏好训练。前两步得到的权重称为\textbf{备忘录读页 LoRA(未训计算器页)}:它只在不开思考的合成备忘录页上训练过,没有见过计算器页,是读页 SFT 的起点;表 2 的读页 LoRA、表 3、表 5、表 6 的第一行都是它。最终权重是三轮偏好训练的结果:LoRA 挂在 16 个全注意力层的 q、o 投影上,另加每层页偏置;页偏置初值 0,最终权重 16 层的取值在 +0.0005 到 +0.0043 之间,接近 0,它的作用没有单独验证。Qwen3.5-9B 用于复现,LoRA 挂在 8 个全注意力层的 q、o 投影上,页偏置不训练。其余各表注明所用权重。

\textbf{任务。}

\begin{itemize}
\item 私有资料问答:私有工具表(内部命令行工具与脚本参数,17 块,16 题)和工程手册(142 KB,140 块,12 题),都是我们自己的工程文档。不给资料时模型只答对 3/16 和 0/12,说明它不掌握这些内容。我们也测过一份标准库函数文档,模型本来就会(不给资料也答对 16/20),不计入结论。
\item 算术(受控测试):GSM8K \citep{cobbe2021gsm8k} 测试集按固定种子打乱后的前 80 题;大样本复核用其后的 400 题,与前 80 题不重合。
\item 留出文字资料问答:原为 62 题,其中“tb push 从 JSONL 文件读入一批点用哪个参数”一题就是贯穿例子,与提示中的示例问答几乎相同,答案 \texttt{--points} 就写在示例里,因此从留出集剔除。剩下 61 题:合成备忘录 48 题(由程序生成的个人备忘录库,键唯一),私有手册与工具表 13 题(手册 6、工具表 7)。LD3 的留出问答数字都按 61 题从逐题输出重算;Qwen3.5-9B 的逐题输出不在本机,只按分项报合成备忘录,私有手册与工具表一项仍含该题。题目不参与训练采样;手册和工具表这两份文档本身也出现在训练采样中(题目按奇偶分开),备忘录库另行生成,但与训练库的词表有少量重叠(48 题中 6 题的事实曾出现在训练采样的页里)。
\item 读出探针:64 KB 数据切成 64 个 1 KB 块,其中一块随机位置藏 \texttt{KEY:} 加 8 个可打印字节,问 grep 的结果;40 题留出。
\end{itemize}
\textbf{口径。} 贪心解码。算术与留出问答开思考(算术用低档思考),私有资料问答、读出探针和多轮资料问答不开思考。思考开头的预填:算术为 \texttt{Given:},留出问答为检索指令前缀 \texttt{\#!检索: }。协议护栏:算术前 40 字节、留出问答前 20 字节不许出特殊 token;算术另开 \texttt{= } 行之后行首禁 \texttt{=} 的护栏。熔断只用于算术:单题指令超过 12 条、同一公式重复、单题超过 300 s 即停,记为写到上限。留出问答每条轨迹最多检索 3 次、最多生成 400 字节;算术最多生成 2,000 字节。检索:留出问答用评测检索器,表 2 用按问题预挂,表 9 用零训练块打分对照(均见 3.5 节);其余各表不检索,算术用计算器,读出探针和多轮资料问答直接挂上含答案的块。GSM8K 的“读页正确”指模型在指令后写出的第一个数等于服务端的结果。LD3 的结果都是一次训练、一次贪心评测;80 题上约 $\pm$3 题是噪声,400 题的 95\% 置信半宽约 $\pm$2.2 个百分点。最终权重是在同一套 GSM8K 80 题和留出集上,从十余个训练变体中挑出的;Qwen3.5-9B 的最终权重同样如此。表中这些数字因此是挑选后的最好值;更大题量与多次训练的区间未测(第 7 节)。

\subsection{依赖确定性资料:新知识与隐知识}
本节检验对模型不掌握的知识,有资料可读时生成是否变得准确。表 2 是私有资料问答,按问题预先挂页,不开思考:用问题做字面检索,再用生成模型的隐状态重排,选 4 块挂上(检索器见 3.5 节,选块方式的比较见 6.8 节),模型不自己发指令。不给资料时,模型对工具表答对 3/16、手册 0/12,答错的全是自信的编造,编出不存在的命令选项和参数。贯穿例子那一问(\texttt{tb push} 从 JSONL 文件读入一批点用哪个参数)也在其中:不给资料时模型答 \texttt{--from-jsonl},工具里并没有这个参数;挂上工具表页后答 \texttt{--points}。挂上资料页后答对 15/16 和 9/12,与把同样的块原文放进上下文(15/16、10/12)相差 0–1 题,提示长度短 10–14 倍。表中的读页 LoRA 是备忘录读页 LoRA,没有见过这两份文档;完全零训练时答对 14/16 和 9/12。

\begin{table}[htbp]
\centering
\footnotesize
\caption{私有资料问答(按问题预挂 4 页,不开思考;检索器:按问题预挂)。除“零训练”一栏外都挂备忘录读页 LoRA。提示 token 为挂页 / 原文进上下文。}
\label{tab:private}
\begin{adjustbox}{max width=\textwidth}
\setlength{\tabcolsep}{3.5pt}
\begin{tabular}{lrrrrrrr}
\toprule
资料 & 题 & 不给资料 & 原文进上下文 & zmem(零训练) & zmem(备忘录读页 LoRA) & 选块命中 & 提示 token \\
\midrule
私有工具表 & 16 & 3 & 15 & 14 & 15 & 16/16 & 410 / 4,325 \\
工程手册 & 12 & 0 & 10 & 9 & 9 & 10/12 & 326 / 4,463 \\
\bottomrule
\end{tabular}
\end{adjustbox}
\end{table}
手册上有 2 题没有选中含答案的块。在这类资料上,答对与否主要取决于选块是否命中,而不是模型自己的知识。

模型在思考中自己发检索指令时,同样能依赖资料。这里思考开头预填检索指令前缀 \texttt{\#!检索: },模型补写关键词,服务端检索并挂页,模型据页作答。最终权重在 61 题留出问答上答对 55 题:合成备忘录 44/48,私有手册与工具表 11/13(手册 6/6、工具表 5/7),没有一题在命中资料后仍答“资料里没有”。各训练阶段的对比见第 6.5 节。

一个代码示例说明同样的效应,也说明零训练时预挂页与中途挂页的差别。这个示例在服务端实现上用零训练的 int4 权重运行。我们虚构了一个模型不可能见过的内部消息库,让 LD3 用它写一个函数。不给资料时,模型自己承认没有文档、按常见模式推测,4 个接口名错了 3 个;服务端在预填充前挂上该库的手册页时,模型先把页里的三行函数签名复制进思考,写出的代码里连接、发布、关闭三个调用和参数全部正确。改由模型在思考中途自己发检索指令时,页已经挂上,模型却连写三行检索指令就结束,没有写代码;换上一个同类任务(检索后按页写代码)的示例后,模型才采信页。

\subsection{受控测试:从页上逐字复制数字(GSM8K)}
计算本身并不难,本节用它做受控测试:计算器的结果是模型心算不出、只能从页上逐字复制的数,对错可以精确判定,能检验“读页”这一能力本身。GSM8K 上,模型在思考中自己发计算器指令,服务端精确求值。表 3 比较了四种做法。“等号后注入”是一种把结果写进上下文的对照:服务端在生成流里遇到“算式 =”时,把程序算出的结果作为文本写进序列。

\begin{table}[htbp]
\centering
\footnotesize
\caption{GSM8K 80 题(开思考,不检索)。字节与秒均为每题平均。}
\label{tab:gsm}
\begin{adjustbox}{max width=\textwidth}
\setlength{\tabcolsep}{3.5pt}
\begin{tabular}{lrlrrr}
\toprule
做法 & 对/80 & 读页正确 & 心算式子 & 字节 & 秒 \\
\midrule
不用工具 & 78 & — & — & 610 & 69 \\
等号后注入(结果进上下文) & 77 & — & — & 623 & 69 \\
zmem,备忘录读页 LoRA(未训计算器页) & 67 & 不读页 & 64 & 238 & 39 \\
zmem,最终权重 & 78 & 193/194 & 1 & 281 & 39 \\
\bottomrule
\end{tabular}
\end{adjustbox}
\end{table}
最终权重答对 78 题,与不用工具时持平;194 次指令里 193 次从页上正确复制结果;思考里只剩 1 个心算式子;输出字节是不用工具时的 46\%,耗时 57\%。这 80 题上不用工具的基线已经很高(97.5\%),剩下的错误在读题与列式而不在算术:“等号后注入”292 次干预没有纠正任何一步。因此这项测试说明的是:训练后模型能在思考中自己发指令、从页上逐字复制新数并沿用,成绩不降,输出更短;它不以提高算术分数为目标。在其后 400 题上(PyTorch 实现),最终权重的前一轮权重(第二轮)答对 381 题(95.2\%),另一条迭代支线的第三轮权重(与最终权重共用第一轮,之后另走两轮)答对 378 题,差别在噪声内(McNemar 检验 p$\approx$0.51)。最终权重与不用工具基线在这 400 题上未测。

\subsection{挂载方式:由谁编码,挂几层}
表 4 用读出探针比较页的编码与挂载方式。评测时强制把正确块放进挂载集合,只测读出;“8 字节全对”按载荷的 8 个字节全部正确计。

\begin{table}[htbp]
\centering
\footnotesize
\caption{读出探针(40 题,不开思考,正确块一定挂上,不检索)。}
\label{tab:mount}
\begin{adjustbox}{max width=\textwidth}
\setlength{\tabcolsep}{3.5pt}
\begin{tabular}{llll}
\toprule
编码方 & 挂载层 & 训练 & 8 字节全对 \\
\midrule
外来编码器(10M 参数) & 2 层 & 编码器与投影,240 步 & 0/40 \\
生成模型自己 & 2 层 & LoRA,学习率 3e-4,240 步 & 0/40 \\
生成模型自己 & 全部 16 层 & 零训练,强制以 \texttt{KEY:} 开头 & 12/40 \\
生成模型自己 & 全部 16 层 & LoRA,学习率 3e-4 & 读出丧失(交叉熵 0.43$\rightarrow$4.5) \\
生成模型自己 & 全部 16 层 & LoRA,学习率 2e-5,120 步 & \textbf{40/40} \\
(对照)原文进上下文 & — & 零训练,强制以 \texttt{KEY:} 开头 & 35/40 \\
\bottomrule
\end{tabular}
\end{adjustbox}
\end{table}
挂满全部全注意力层后,零训练即可读出 12/40(载荷字符 30\%),小 LoRA 把它提到 40/40。外来编码器挂上去读不出;但它只在两层上测过,而生成模型自己编码、只挂两层时同样读不出,所以这组对照不足以单独确定编码方的作用。层数一侧也有一个混杂因素:只挂两层的那一臂用的学习率是 3e-4,而这个学习率在 16 层上也会破坏读出;两层的零训练读出没有测。零训练时模型自由生成会回答“需要先读取数据”,强制以 \texttt{KEY:} 开头后能力才显出来,这是行为缺口而不是能力缺口。用 40/40 那一臂的权重,在数据命令之前插入 3 轮无关对话(共 297 token),正确块强制挂上时仍是 40/40。

\subsection{训练各阶段的作用}
本节用三组对照检查第 4 节两段训练各自的作用:读页 SFT 的消融、偏好训练各阶段的比较、训练规则的单因素对照。

\textbf{读页 SFT 的消融。} 表 5 用 GSM8K 轨迹做 teacher forcing 对照:同一批 94 条指令,其中 60 条的结果是思考里没出现过、只能从页上读的新数;\textbf{篡改页}把页上的数加 7,模型写出篡改后的数(复制篡改值)才说明它真的在读页。表中的\textbf{偏移头}是早期的页格式:不套角色外套,只在页正文前加一行文本,写明数据编号、字节偏移与长度;reference 是 3.3 节的角色外套。

\begin{table}[htbp]
\centering
\footnotesize
\caption{读页 SFT 的消融(teacher forcing,新数 60 条;不检索)。第一行是备忘录读页 LoRA(未训计算器页)。}
\label{tab:readsft}
\begin{adjustbox}{max width=\textwidth}
\setlength{\tabcolsep}{3.5pt}
\begin{tabular}{llllrrrr}
\toprule
版本 & 监督范围 & 页可见时机 & 外套 & 步 & 不挂页 & 挂页 & 复制篡改值 \\
\midrule
备忘录读页 LoRA & — & — & — & — & 47 & 47 & 0 \\
A & 整段 & 段开头起 & 偏移头 & 200 & 44 & 57 & 12 \\
B & 只监督 \texttt{= N} 行 & 段开头起 & 偏移头 & 120 & 46 & 49 & 1 \\
C(采用) & 只监督 \texttt{= N} 行 & 按指令分段 & reference & 150 & 35 & 60 & 39 \\
D & \texttt{= N} 行及后 16 字节 1.0,其余 0.2 & 按指令分段 & reference & 150 & 27 & 59 & 36 \\
\bottomrule
\end{tabular}
\end{adjustbox}
\end{table}
挂着备忘录读页 LoRA 时,挂页与不挂页写出的数逐条相同,复制篡改值 0 条:所谓读对的 47 条全是心算。C 之后复制篡改值 39 条,模型开始采信页。B 与 C 之间除页可见时机外,外套和步数也不同,但 B 的首步损失只有 0.017,说明页从段开头可见时模型无需读页就能预测 \texttt{= N} 行。监督整段(A)或给其余 token 0.2 权重(D),在 GSM8K 真题上都会把合成模板和示例的公式形状带进来。把同样的结果作为文本放进上下文时,模型 30/30 复制正确、复制篡改值 24/30,说明结果的组织方式本身没有问题,缺的是页这条通路的训练。

\textbf{偏好训练。} 表 6 是各阶段在 GSM8K 80 题与留出问答 61 题上的结果。两种偏好训练都从读页 SFT 权重出发,是并列的两支:一支只用一轮计算题对子(54 对),一支混入文字题对子并按 4.3 节迭代三轮,后者即最终权重。

\begin{table}[htbp]
\centering
\footnotesize
\caption{训练各阶段(GSM8K 80 题,开思考,不检索;留出问答 61 题,开思考,评测检索器)。}
\label{tab:stages}
\begin{adjustbox}{max width=\textwidth}
\setlength{\tabcolsep}{3.5pt}
\begin{tabular}{lrlrrl}
\toprule
权重 & GSM8K & 读页正确 & 心算式子 & 字节 & 留出问答 \\
\midrule
备忘录读页 LoRA(未训计算器页) & 67 & 不读页 & 64 & 238 & 未测 \\
读页 SFT & 71 & 102/103 & 70 & 282 & 未测 \\
读页 SFT $\rightarrow$ 计算题偏好训练(一轮) & 74 & 151/155 & 14 & 290 & 48/61 \\
读页 SFT $\rightarrow$ 混合偏好训练(三轮迭代,最终) & 78 & 193/194 & 1 & 281 & 55/61 \\
\bottomrule
\end{tabular}
\end{adjustbox}
\end{table}
读页 SFT 之后读页 103 次里 102 次正确,但答对数只有 71,错误在列式和照搬示例。只用计算题对子的那一支,不挂页时的心算成绩从 35/60 回到 44/60,读页 SFT 削弱的推理能力得到恢复;复制篡改值从 39 降到 14,即页与自己算出的结果冲突时,这一支倾向信自己。最终权重的篡改页测试未测。这一支在留出问答上为 48/61;它此前经过备忘录读页与多页枚举训练(4.2 节),而读页 SFT 权重的留出问答未测,所以不能把这一成绩归于计算器页上的训练。

\textbf{规则的对照。} 4.4 节规则 1、3、4 各有一组单因素对照(同起点、同对子来源),规则 2、5 的对照还有其他差别。在 GSM8K 上,规则 3、4 的作用可以看到:截断循环的 rejected 时 48 题,不截断时 76 题;含 chosen 少调工具的对子时 69 题,剔除后 78 题。同样这几组权重在留出问答上的差别都在 4 题以内,方向也不一致:规则 3 为 53/61 对 51/61,规则 4 为 52/61 对 53/61,规则 1 为 47/61 对 51/61,规则 2 为 46/61 对 45/61。这些规则的作用只在算术任务上可见。

\textbf{位置与普通能力。} 训好的读页能力对页的位置不敏感:读页 SFT 权重上,页排在序列之前与紧贴提示末尾,读页 60/60 对 59/60。不挂页时模型只多一个小 LoRA:在读出探针上训练的那个 LoRA 常驻时,30 题普通能力探针 29/30,原模型 30/30(温度 0.6 采样);最终权重的普通能力未测。

\subsection{在 Qwen3.5-9B 上复现}
Qwen3.5-9B 是 BPE 词表的通用模型,8 个全注意力层挂页。训练沿用同一框架(读页 SFT 加 on-policy 偏好训练),细节有四处不同:读页 SFT 的数据是计算器 60\%、备忘录检索 40\%,监督复制页内容的行与最终答案;页偏置不训练;采样温度 0.7;偏好训练不用规则 5(加上它时 GSM8K 从 76 降到 63,见 4.4 节)。表 7 是结果。零训练时 9B 在思考中不采信挂上的页,与 LD3 在计算器页上的表现一致:合成备忘录 0/48,全部 62 题中 57 题答“资料里没有”。读页 SFT 200 步(不到 5 分钟)后合成备忘录 34/48,偏好训练后 42/48,GSM8K 同时从 66 升到 77。

\begin{table}[htbp]
\centering
\footnotesize
\caption{Qwen3.5-9B(留出问答开思考,评测检索器;GSM8K 80 题,开思考,不检索)。私有手册与工具表一栏含 tb push 题(共 14 题),逐题输出不在本机,未能剔除。}
\label{tab:q9}
\begin{adjustbox}{max width=\textwidth}
\setlength{\tabcolsep}{3.5pt}
\begin{tabular}{lrrrr}
\toprule
权重 & 合成备忘录 & 私有手册与工具表(含 tb push 题) & GSM8K & 心算式子 \\
\midrule
零训练 & 0/48 & 1/14 & 66 & 195 \\
不用工具(纯思考) & — & — & 74 & 785 \\
读页 SFT & 34/48 & 4/14 & 76 & 44 \\
读页 SFT $\rightarrow$ 偏好训练 & 42/48 & 5/14 & 77 & 60 \\
\bottomrule
\end{tabular}
\end{adjustbox}
\end{table}
在 Qwen3.5-9B 的手册与私有工具表题目上(共 28 题,其中 14 题属于留出集,含 tb push 题),我们分开了三种失分来源。把含答案的块直接放进上下文时,答案出现在思考中的有 27/28(按 \texttt{\textless{}/think\textgreater{}} 之后的回答判分只有 3/28,因为英文思考过长被截断);跳过检索、直接挂上含答案的块时 19/28;留出集的 14 题走完整流程(自己发指令检索)时 5/14。差距一半在关键词(英文标识符被译成中文,检索不到),一半在读密集文档。

\subsection{开销:上下文与延迟}
本节测三项开销:多轮对话中的上下文与预填充(MLX 实现)、页缓存命中时的首 token 延迟(服务端实现)、单次检索的延迟(服务端资料库)。三项来自不同的实现与硬件,分开报告。

\textbf{多轮资料问答。} 3 个备忘录库各问 8 轮(表 8),每轮直接挂上含答案的块,不检索。原文进上下文时,每轮预填充约 1,170 token,随对话变长在 2.7–2.9 s 之间逐轮变慢,8 轮后序列 KV 9,494 个位置、约 622 MB;zmem 每轮预填充约 150 token、恒定 0.49 s,8 轮后序列 KV 1,350 个位置、约 88 MB,解码快 14\%。两者都答对 24/24。

\begin{table}[htbp]
\centering
\footnotesize
\caption{多轮资料问答的开销(LD3 8 位,MLX 实现,Apple M5 Pro,8 轮,不开思考,不检索)。答对为 3 个库合计,其余为第一个库,另两个库与之相差不超过 4\%。}
\label{tab:ctx}
\begin{adjustbox}{max width=\textwidth}
\setlength{\tabcolsep}{3.5pt}
\begin{tabular}{lll}
\toprule
指标 & 原文进上下文 & zmem \\
\midrule
答对 & 24/24 & 24/24 \\
每轮预填充 & 约 1,170 token,2.7–2.9 s & 约 150 token,0.49 s \\
8 轮后序列 KV & 622 MB & 88 MB \\
页的编码 & — & 冷 2.33 s / 块,缓存命中 0 \\
8 轮合计预填充 + 冷编码 & 22.3 s & 3.9 s + 16.3 s = 20.2 s \\
页缓存 & — & 每 1 KB 块约 71 MB,共 7 块 495 MB \\
\bottomrule
\end{tabular}
\end{adjustbox}
\end{table}
页本身的 K/V 与把同样的原文放进上下文一样大:1 KB 块(含外套与补齐)在 16 层上约 71 MB。zmem 省下的不是页的存储,而是每轮的重复预填充和序列长度;页存在页缓存里,跨轮、跨请求共用。首次访问一块资料时,编码页与预填充原文的代价相近:冷块编码 2.33 s,第一个库 8 轮里 7 块为冷块,冷编码合计 16.3 s,加上预填充共 20.2 s,原文进上下文的预填充合计 22.3 s。挂页的代价只在页缓存命中时远小于预填充,收益在复用与长对话中增大。

\textbf{页缓存。} 在服务端实现上(int4 权重、零训练、单卡 RTX 6000 Ada),同样两页的第二次请求命中页缓存,首 token 延迟从 2,037 ms 降到 228 ms。

\textbf{资料服务。} 3.5 节的检索在 312 MB 资料上平均 1.24 ms(Apple M5 Pro,单线程),远小于一步解码的时间,可以在生成循环内同步执行;同步执行的代价见第 7 节。与“工具调用 + 客户端往返”的端到端延迟对照未测。

\subsection{检索:字面与稠密}
我们比较了零训练的三种块打分:字面匹配(主键串在块中的出现次数)、生成模型第 31 层隐状态的余弦(逐 token 取最大)、第 47 层注意力的 K$\cdot$Q(表 9)。在读出探针上,字面 20/20、隐状态 19/20、K$\cdot$Q 4/20;在键唯一的备忘录库上(单精度打分,并列按最差名次计),字面 36/36,隐状态和 K$\cdot$Q 都是 0/36,三路等权合并只有 5/36。

\begin{table}[htbp]
\centering
\footnotesize
\caption{零训练块打分(前 1 命中;检索器:零训练块打分对照)。}
\label{tab:retr}
\begin{adjustbox}{max width=\textwidth}
\setlength{\tabcolsep}{3.5pt}
\begin{tabular}{lrrrr}
\toprule
任务 & 字面 & 隐状态余弦 & 注意力 K$\cdot$Q & 三路等权合并 \\
\midrule
读出探针(20 题) & 20 & 19 & 4 & 12 \\
备忘录,键唯一(36 题) & 36 & 0 & 0 & 5 \\
\bottomrule
\end{tabular}
\end{adjustbox}
\end{table}
因此 zmem 的检索以字面为主;6.2 节的按问题预挂页在字面候选内用隐状态重排,隐工具的检索只用字面。这一结论只针对零训练、直接用生成模型的隐状态打分;LatentRAG 用经过训练的隐 token 做稠密检索 \citep{zheng2026latentrag},与本文的设定不同。与常规稠密检索器(嵌入模型)的对照未测。

\subsection{零训练迁移到压缩 KV 的大模型}
前面两个生成模型都要经过读页训练,才会采信思考中途挂上的页(6.2、6.6 节)。本节检验一个更大的模型能否不经任何训练就用上 zmem,并说明在另一种注意力结构上页怎样挂。模型是 DeepSeek-V4-Flash-Vision-Exp \citep{deepseek2026v4flash}(下称 DS4,只用文本输入),不挂任何 LoRA。

\textbf{页在压缩 KV 上的挂法。} DS4 共 43 层,前馈为 MoE(每层 256 个路由专家,每个 token 激活 6 个)。每层注意力由 128 token 的滑动窗口和一段压缩 KV 组成:前 2 层只有滑窗;其余 41 层里,21 层把每 4 个 token 压成一个条目,由一个索引器为每个查询从中选出前 512 个(下称 CSA 层),20 层把每 128 个 token 压成一个条目并全部参与注意力(下称 HCA 层)。窗口之外的 token 只以压缩条目的形式被看到。因此在 DS4 上,挂一页就是把这页在各层的压缩条目(CSA 层的 4:1 条目与索引器的键、HCA 层的 128:1 条目)写进对话之前的保留槽位。页补齐到 128 token 的整数倍,紧贴对话右对齐排列,最新的页离对话最近;每页单独前向编码,只看见自己,按所在的绝对位置施加旋转位置编码;没挂页的槽位在 CSA 的选取和 HCA 的注意力里屏蔽;滑窗只含对话 token,不跨进页区。思考中途挂页时,已经写出的 token 不重算,它们的 K/V 里没有这页,只有之后的 token 看得见页,这与 LD3 上的挂载语义相同。与 3.4 节不同,DS4 的索引器键在施加位置编码之后还要经过 Hadamard 旋转和 FP4 量化,不能先在规范位置编码再旋转,所以页的位置变化时我们在新位置重新编码。挂载实现为 DeepSeek 发布的参考推理代码上的一个补丁(第 5 节)。

\textbf{前缀重放。} 实现真挂载之前,我们先在 SGLang 上用前缀重放近似:页作为 token 放在 BOS 与对话之间(补齐与排列同上),每次挂页后把“BOS、页、对话、已写的思考”整段重新预填充,再接着生成。已写的思考在重放时也看见了页,所以思考中途挂页的成绩是上界;预挂页时,前缀重放与真挂载的差别只在于页是否单独编码、对话开头的滑窗是否看见页的原始 token。页放在 BOS 之前或之后,成绩相同(私有工具表 16/16、工程手册 9/12、留出问答 53/61)。

\textbf{设置。} 题目、检索器、页的内容格式与 LD3 相同(6.1 节),提示按 DS4 的对话模板渲染;贪心解码;留出问答与算术开思考(高档),私有资料问答与多页、多轮测试不开思考。指令按行触发:生成到任何含换行的 token(词表里共 851 个)就停下检查刚写完的那一行;模型生成的 token 原样拼回,不重新分词。对照有三种:原文进上下文;结果写进思考,即把页的原文作为文本插进思考流;DS4 原生工具调用,即按它的对话模板发出工具调用,工具结果作为一轮消息写回对话,再开新一轮思考。前缀重放与各对照跑在 SGLang 上(4$\times$H200,官方 FP8/FP4 权重,表 10);真挂载跑在参考实现上(4$\times$H200,专家权重由 FP4 无损转为 FP8,表 11)。两套实现的数值路径不同,同一提示下的贪心输出在几十个 token 后开始出现措辞差异,因此分表报告,只在表内比较。

\begin{table}[htbp]
\centering
\footnotesize
\caption{DS4 零训练,SGLang 实现(贪心;留出问答与 GSM8K 开思考高档)。括号里是每题平均写进对话序列的 token(含提示)。}
\label{tab:ds4sg}
\begin{adjustbox}{max width=\textwidth}
\setlength{\tabcolsep}{3.5pt}
\begin{tabular}{lllrrl}
\toprule
任务 & 不给资料 & 原文进上下文 & 结果写进思考 & 原生工具调用 & zmem(前缀重放) \\
\midrule
私有工具表,预挂 4 页(16) & 4 (83) & 16 (1,392) & — & — & 16 (106) \\
工程手册,预挂 4 页(12) & 0 (66) & 9 (1,667) & — & — & 9 (89) \\
留出问答,思考中检索(61) & — & — & 13 & 56 & 53 \\
GSM8K,思考中计算(80) & 79(不用工具) & — & 78 & 79 & 78 \\
\bottomrule
\end{tabular}
\end{adjustbox}
\end{table}
\textbf{零训练即可用页。} 表 10 中,DS4 不经训练就能读预挂的页,也能在思考中自己发检索指令、读中途挂上的页并据此作答:私有工具表与工程手册上与原文进上下文持平,写进对话序列的 token 少 13–19 倍;留出问答 53/61,答错的 8 题全是检索没有命中含答案的块,命中的 53 题全部答对,没有一题命中后仍答“资料里没有”。GSM8K 上模型每次都从页上复制计算结果(85/85),成绩与不用工具时持平。这与 LD3 和 Qwen3.5-9B 零训练时不采信中途挂上的页不同;我们的猜测是,更强的模型更能照少样本示例里的协议行事,但这一点没有单独验证。

\textbf{与工具调用相比。} 原生工具调用是 DS4 训练过的协议,留出问答 56/61,比前缀重放多 3 题,在 61 题的噪声以内;差别在代价:工具结果平均约 870 token 写进对话历史,前缀重放时模型每题只写 53 token。把结果原文写进思考最差,13/61:原文进入思考流后,模型沿着资料往下复述,61 题里 43 题写到长度上限。GSM8K 上四种做法都在 78–79 题,这项受控测试分不出差别。

\textbf{多页与多轮。} 前缀重放下,页数增加时对话序列不变:查找题的答案页放在 1、4、16、32 页中的最前、中间或最后,挂页答对 30/30、89/90、90/90、89/90,对话序列恒为 67 token;原文进上下文全部答对,序列从 404 增长到 10,935 token;不给资料 0/30。8 轮资料问答中,原文留在历史里答对 24/24,第 8 轮序列 2,992 token;每轮只挂本轮的页答对 23/24,序列 425 token。

\textbf{真挂载。} 表 11 是参考实现上的结果。不挂页时,参考实现与 SGLang 的贪心输出在前 20 余个 token 相同(中位数),之后措辞开始不同;同一实现上的前缀重放在留出问答上也是 53/61,与 SGLang 相同。预挂页时,真挂载与原文进上下文持平:私有工具表 15/16(原文 16/16),工程手册 10/12(原文 9/12);私有工具表上错的一题,模型把用户消息里的数据说明行原样复述后就结束了;每页前垫公共开头(表 12)时为 15/16 和 11/12。思考中途挂计算器页时,已写的思考不重算,模型 92 次读页 91 次正确,GSM8K 79/80,与前缀重放持平。

\begin{table}[htbp]
\centering
\footnotesize
\caption{DS4 零训练,参考实现(贪心;留出问答与 GSM8K 开思考高档)。真挂载为每页单独编码、已写的 token 不重算;括号里是改进页的编码之后:预挂页为每页前垫公共开头,留出问答为同次检索的几页连起来编码并垫公共开头(表 12)。}
\label{tab:ds4kv}
\begin{adjustbox}{max width=\textwidth}
\setlength{\tabcolsep}{3.5pt}
\begin{tabular}{lrrrl}
\toprule
任务 & 不给资料 & 原文进上下文 & 前缀重放 & 真挂载 \\
\midrule
私有工具表,预挂 4 页(16) & 2 & 16 & — & 15(15) \\
工程手册,预挂 4 页(12) & 1 & 9 & — & 10(11) \\
留出问答,思考中检索(61) & — & — & 53 & 37(47) \\
GSM8K,思考中计算(80) & — & — & — & 79 \\
\bottomrule
\end{tabular}
\end{adjustbox}
\end{table}
思考中途挂检索页时差距明显:每页单独编码的真挂载在留出问答上答对 37/61,同一实现上的前缀重放为 53/61。检索命中含答案的块的 52 题中,真挂载只答对 37 题;其余 15 题里有 14 题,模型按页的格式写出一行页上并不存在的“资料页”内容,常见的是日期和航班号对、城市或人名取自页上别的行。表 12 用一组对照拆开原因,所有行都在同一实现上、用同一批题;“整段重算”指每次挂页后把对话与已写的思考整段重新预填充,已写的思考因此也看得见页。

\begin{table}[htbp]
\centering
\footnotesize
\caption{真挂载掉分的拆解(DS4 零训练,参考实现,留出问答 61 题,开思考高档)。}
\label{tab:ds4diag}
\begin{adjustbox}{max width=\textwidth}
\setlength{\tabcolsep}{3.5pt}
\begin{tabular}{lllr}
\toprule
页的编码 & 页的位置 & 挂页后 & 答对 \\
\midrule
每页单独编码 & 槽位区末端 & 不重算(真挂载) & 37 \\
每页单独编码,前垫公共开头 & 槽位区末端 & 不重算 & 43 \\
同次检索的几页连起来编码 & 槽位区末端 & 不重算 & 42 \\
连起来编码,前垫公共开头 & 槽位区末端 & 不重算 & 47 \\
每页单独编码,垫公共开头并挂上一份作共享开头 & 槽位区末端 & 不重算 & 42 \\
连起来编码,垫公共开头并挂上一份作共享开头 & 槽位区末端 & 不重算 & 45 \\
每页单独编码 & 槽位区末端 & 整段重算 & 43 \\
每页单独编码 & 从位置 0 起 & 整段重算 & 43 \\
同次检索的几页连起来编码 & 从位置 0 起 & 整段重算 & 53 \\
(对照)前缀重放,页作为 token 在序列里 & 从位置 0 起 & 整段重算 & 53 \\
\bottomrule
\end{tabular}
\end{adjustbox}
\end{table}
表 12 有三点结论。第一,页的绝对位置不影响结果(43 对 43),掉分不来自位置编码。第二,页的编码方式影响大。几页各自单独编码时,每页都从“序列开头”算起;在每页前垫一段公共开头(BOS 加一行说明,补齐到 128 token,与页一起编码,但只挂页本身的条目),或把同一次检索的几页连起来编码,各找回 5–6 题,两者同用为 47;在整段重算的条件下,连起来编码直接回到 53。垫公共开头时页仍各自独立编码,可以单独复用和换下;连起来编码则以一次检索的结果为单位复用。第三,已写的思考看不到页也有代价:连起来编码时,整段重算与不重算相差 11 题(53 对 42)。计算器页不受这些影响,可能是因为它只有一条结果,内容与刚写完的指令行一一对应;检索页上同类的行很多(一块 1 KB 的备忘录里有十余条带日期的记录),只靠之后的 token 读压缩条目时,零训练的模型容易取错行。这正是 LD3 的读页 SFT 按“页的可见时机与推理一致”训练的情形(4.2 节);一段同样的读页训练能否在 DS4 上补上余下的差距,还没有做。

\textbf{真挂载的多页、多轮与枚举。} 页数多时,页的编码方式影响更大。取前 10 组查找题(每组答案页在最前、中间、最后各一次),每页单独编码时,挂 1、4 页全部答对(10/10、30/30),16 页 18/30,32 页 9/30;每页前垫公共开头、并把最左一页的垫段条目也挂上作为几页共享的开头时,16 页 25/30,32 页 20/30;把全部页连起来编码时,16 页、32 页都是 30/30,与同一实现上原文进上下文相同,对话序列仍为 67 token。一个键有多条记录、要逐条列全时(平均 13.6 页),每页单独编码一条不差 0/28,逐条召回 0.15,多列 152 条;垫公共开头并挂上共享开头时仍为 0/28(逐条召回 0.09);全部连起来编码时 11/28(逐条召回 0.89,多列 51 条);原文进上下文 18/28。8 轮资料问答中(每轮 1 页),每轮只挂本轮的页答对 22/24,页累积 20/24,原文留在历史里 24/24。在私有资料问答上,先预填充问题、再挂页(问题 token 看不见页)时,私有工具表 12/16、工程手册 8/12,比问题之前挂页低 2–3 题。

综合起来,DS4 零训练时,页之间互相看得见、挂得又早(问题和已写的思考都看过页)时,真挂载与原文进上下文持平;页各自单独编码,或在问题与思考之后才挂上,都会掉分,页越多掉得越多。页单独编码的好处是能按页复用、单独换下;在 DS4 上要保住这一点,需要一段读页训练,让模型适应单独编码、中途挂上的页(4.2 节在 LD3 上做的就是这类训练),这还没有做。

\textbf{页的大小。} DS4 上每个页 token 的压缩条目共 6,880 字节(41 个压缩层,bf16,按缓存张量形状计),1,000 token 的页约 6.9 MB。窗口之外的普通对话 token 在 DS4 上长期占用的也是同样的压缩条目,所以在这种结构上,页并不比原文进上下文更省 KV 存储;省下的是对话序列的长度、跨轮跨请求的重复预填充,以及换页的能力。这与 6.7 节在 LD3 上的结论一致:页的 K/V 与同样原文一样大,收益来自复用。

\textbf{短板。} 前缀重放下(表 10 的实现)有两项弱于原文进上下文。第一,同一个键有多条记录、要求逐条列全时,挂页一条不差 12/28,原文 19/28,逐条召回接近(0.94 对 0.96),差在多列了不属于该键的记录(14 条对 6 条)。第二,页与模型自己的判断冲突时,模型多半信自己:把计算器页上的结果加 7,90 次读页中写出篡改值 30 次、写出真值 60 次,GSM8K 降到 52/80。对检索类的新知识与隐知识,模型没有自己的答案可依,只能依赖页(表 10 不给资料时 4/16、0/12)。

\section{局限与后续工作}
本节列出现有证据的边界和尚未覆盖的部分。

\textbf{实验规模与模型选择。} LD3 的结果是一次训练、一次评测的小样本(20–80 题),80 题上约 $\pm$3 题是噪声;最终权重是在评测集上从多个变体中挑出的。需要在更大的题量上、以多次训练给出区间,并补同类方法(检索增强、预计算 KV 的方法、常规稠密检索器)的对照。

\textbf{尚未完成的测量。} 以下各项在正文中标为“未测”:最终权重与不用工具基线的 GSM8K 400 题;最终权重的篡改页测试与普通能力探针;读页 SFT 及其之前权重的留出问答;与“工具调用 + 客户端往返”的端到端延迟对照;与常规稠密检索器的对照;Qwen3.5-9B 剔除 tb push 题后的私有手册与工具表成绩(逐题输出需从训练机取回)。

\textbf{依赖资料的另一面。} 模型依赖资料,资料错了它也会照用:读页 SFT 之后,把计算器页上的数改错,模型 60 条里有 39 条写出篡改后的数。偏好训练改变了这一点:只用计算题对子的那一支,在页与自己算出的结果冲突时倾向信自己,复制篡改值降到 14/60;最终权重未测。资料应标注来源与可信等级,冲突资料的处理还没做。

\textbf{多页枚举。} 一个键对应多条记录时,需要同时读多页并逐条列出。原文进上下文召回 0.79,只做单页读出训练时召回 0.08,加枚举训练后 0.40;差距在候选多的题上,要用更大的训练页数。

\textbf{密集页上复制错行。} 留出问答的错误多是页上同一日期有 2–3 行不同事项时复制了别的行,甚至把两行拼成页上不存在的一行;需要像读数那样做一段只监督逐行复制的 SFT。

\textbf{Gated DeltaNet 层看不到页。} 页只挂在全注意力层上,LD3 四分之三的层看不到页;长程信息要靠注意力输出带进递归状态。把页的递归终态作为初始状态注入,在 60 题备忘录问答(查找 35、计数 10、比较 6、最早 9)上没有增益(55/60 对 55/60)。页位置不敏感的结论只在 3 页以内的短页上测过。

\textbf{就地执行的代价。} 检索与计算器在生成循环内同步执行,执行期间同一批次里其他请求的解码也被阻塞;检索平均 1.24 ms,但 99 分位 8.35 ms,资料库更大或工具更慢时需要改为异步执行。投机解码下与普通解码逐 token 相同,只在贪心解码下验证过。

\textbf{任务覆盖。} 只测了单跳检索、短答案和算术;代码(要逐字复制标识符)、多跳检索、长答案没有系统评测;留出集的文档重叠见 6.1 节。

\textbf{大模型零训练的边界。} DS4 上的结果是零训练、一次贪心评测;思考中途挂上的检索页,真挂载比前缀重放低 6–16 题(视页的编码方式),页多时单独编码掉分更多(挂 32 页 9/30),要连起来编码,失去按页复用;余下的 6 题与已写的思考看不到页有关(连起来编码时,挂页后整段重算可回到 53),读页训练或局部重算能否补上还没做。DS4 上页的 KV 与窗口外的普通 token 一样大,页省的是对话序列与重复预填充,不是 KV 存储。

\textbf{服务接入。} 本文训练的 LoRA 还没有在服务端实现上加载评测;按行识别的跳过规则只在服务端实现,未经评测;资料更新后的效果只在设计上成立,没有专门的实验;在 SGLang 等通用推理引擎中的接入也还没做,DS4 的真挂载只在参考推理代码上实现。

\section{结论}
zmem 让推理服务端在生成过程中按模型的请求补充确定性资料:模型在思考中单独写一行指令,服务端按行识别、就地执行,把结果写成页,由生成模型自己编码后挂到全部全注意力层上;资料走注意力,不走上下文。资料服务用倒排字面索引和按内容的页缓存,检索的代价远小于一步解码,页缓存命中时挂页只需上传与旋转。实验表明,对模型不掌握的知识,生成由此可以依赖资料而不是参数里的记忆:在私有资料上,答对数从 3/16、0/12 提高到 15/16、9/12,与原文进上下文相当;模型自己发检索指令时,留出问答中合成备忘录答对 44/48,私有手册与工具表答对 11/13;在算术这一受控测试上,模型从页上逐字复制结果,成绩不降。在我们的设置下,做到这一点依赖两件事:页由生成模型自己编码并挂满全部全注意力层,以及两段训练——读页 SFT 教会能力,on-policy 偏好训练养成习惯。这类知识因此不必训进模型:模型只需知道去查什么、怎么用查到的东西,答案是否准确主要取决于资料与选块。在滑窗加压缩 KV 结构的 DeepSeek-V4-Flash 上,模型不经训练就能读预挂的页和思考中途挂上的计算器页;思考中途挂上的检索页,要把几页一起编码、并让已写的思考看过页,才能达到前缀重放的上界;页多时连起来编码,挂 32 页仍与原文进上下文持平。

\section*{致谢}
张栗伟想在这里感谢家人:感谢母亲把我抚养长大;感谢妻子,让我能安心工作;感谢女儿和儿子,给我带来无穷的快乐。如果这项工作对你有用,希望你能告诉我,我想讲给妈妈听,让她高兴高兴。

\IfFileExists{en.tex}{}{%
\clearpage
\bibliographystyle{plainnat}
\bibliography{references}
}

\end{document}